\documentclass[10pt]{article}
\usepackage[preprint]{tmlr}

\usepackage[T1]{fontenc}
\usepackage[utf8]{inputenc}
\usepackage{hyperref}
\usepackage{url}
\usepackage{booktabs}
\usepackage{graphicx}
\usepackage{xcolor}
\usepackage{amsmath}

\newcommand{\ft}{\texttt{free\_text}}
\newcommand{\tc}{\texttt{table\_cite}}
\newcommand{\tca}{\texttt{table\_cite+abstain}}
\newcommand{\tnc}{\texttt{table\_nocite}}
\newcommand{\floc}{\texttt{free\_loc}}
\newcommand{\orc}{oracle}
\newcommand{\rz}{robust $z$}
\newcommand{\lstm}{\texttt{lstm\_static}}
\newcommand{\tm}{Telemanom}
\usepackage{amssymb}

\title{Matched-Yield Comparisons of Small Language Models and Copy Scripts for Checkable Telemetry Anomaly Explanations}

\author{Jorge Ram\'{o}n {Fonseca Cacho} \\
  University of Nevada, Las Vegas \\
  \texttt{jorge.fonsecacacho@unlv.edu}}

\def\month{MM}
\def\year{YYYY}
\def\openreview{\url{https://openreview.net/forum?id=XXXX}}

\begin{document}
\maketitle

\begin{abstract}
Can a script that copies a detector's evidence table into cited claims describe a spacecraft telemetry anomaly as well as a language model?
On a rebuilt 300-event test split, we compare prompted and fine-tuned Qwen2.5 3B and 7B models with plain and filtered copy scripts.
At full output under the oracle and robust $z$ detectors, the prompted models and the fine-tuned 3B model trail the plain script; the fine-tuned 7B model is ahead of it on the fixed scorer (by 0.028 under the oracle detector, comparable to a retraining shift), has no detectable strict-scorer lead over $K{=}4$, and trails a sign-rule variant.
At matched yield (post hoc), the fine-tuned 7B model leads $K{=}4$, the weaker comparator at this yield, in every ranker pairing under the oracle and robust $z$ detectors (best rankers, per event, not equal yield: 0.081 [0.057, 0.104] and 0.059 [0.032, 0.088]).
Against the plain script, the best rankers give a nominal, unadjusted strict-scorer difference per event under the oracle detector (0.017 [0.002, 0.033]), no larger than a retraining shift, and no detectable difference under robust $z$; against the sign-rule script, no difference is detectable with the best rankers.
Under Telemanom the best rankers show no strict-scorer difference against any script, and a small lead appears only against the plain script ranked by logistic regression or a heuristic.
At $K{=}4$'s yield, the model's coverage is about 0.10 above that of the gradient-boosted plain script under the oracle detector and within 0.02 in point estimate under robust $z$ and Telemanom; at 2 claims per event under Telemanom, the model's gradient-boosted ranker covers fewer events ($-$0.134 [$-$0.183, $-$0.045]).
\end{abstract}

\section{Introduction}
\label{sec:intro}

A spacecraft sends down hundreds of telemetry channels, and an anomaly detector watches them.
When the detector raises a flag, the operator has to find out which channels moved, when, in which direction and in what order, before anyone can reason about why.
A language model could write that first description.
If it does, every statement it makes should point to the detector evidence it relies on, so that a person or a program can check it, and it should not invent a physical cause that the telemetry cannot prove.

Asking a model to cite an evidence table is a natural way to get checkable statements, and under the oracle and robust $z$ detectors it raises claim precision well above a free-text model that sees only raw values (Table~\ref{tab:ablation}, last column).
That comparison, however, mixes two things.
The cited model receives the detector's intervals, directions and $z$-scores, and its claims largely repeat those fields.
A short script could copy the same fields into the same JSON, add the citations and an abstention, and never invent a row or a cause.
If the script is as precise, the language model adds inference cost without a gain in the precision measured here.

We test that question directly, comparing deterministic scripts with prompted and LoRA fine-tuned Qwen2.5 models on the same events, evidence tables, scorers and detectors.
Because the fine-tuning targets are themselves filtered copies of the evidence table, the fair comparison for a fine-tuned model is a script that filters the table too, with its filter chosen on development data, whereas the targets kept a row only if the fixed scorer, which reads the gold labels, marked it correct.

Our main findings are these.
\begin{itemize}
\item With the oracle and robust $z$ detectors, prompted 3B and 7B models and a fine-tuned 3B model score below the plain copy script on both scorers, with every interval below zero except the fine-tuned 3B model under robust $z$ on the fixed scorer, and under the stricter scorer they are below it with every detector (Section~\ref{sec:prompting}).
\item A fine-tuned 7B model is ahead of the plain script on the fixed scorer under all three detectors (by 0.028 under the oracle detector, comparable to a retraining shift), and on the stricter scorer only with the robust $z$ detector (Section~\ref{sec:primary}).
\item Against three scripts whose row filters are tuned on development data, the fine-tuned 7B model has no detectable strict-scorer lead under any detector over the one with the structure of its training targets, keeps a strict lead under robust $z$ over the one that also tunes the number of rows, and, at full output, is behind the variant that may write mixed-direction rows as the sign of their peak $z$, and that also differs from $K{=}4$ in width, row caps and temporal relations, under the oracle and robust $z$ detectors (Section~\ref{sec:filtered}).
\item At matched yield, in a post-hoc comparison, the fine-tuned 7B model beats $K{=}4$, the weaker, target-shaped filtered script at this yield, under the oracle and robust $z$ detectors in all nine pairings of the model's rankings (agreement and learned rankers trained on strict development verdicts) with the scripts' rankings (best against best, 0.081 [0.057, 0.104] and 0.059 [0.032, 0.088], per event). This per-event matching caps each script event at the model's kept count but cannot add claims where the script has fewer, so it is not equal yield: with the best rankers, $K{=}4$ keeps 3.14 against the model's 3.76 claims per event under the oracle detector and 3.32 against 4.07 under robust $z$. Global thinning to equal overall yield gives larger leads over $K{=}4$, 0.172 [0.145, 0.197] and 0.140 [0.110, 0.171]. Against the plain script, the stronger comparator at this yield, the best rankers on both sides give a nominal, unadjusted strict-scorer difference per event under the oracle detector (0.017 [0.002, 0.033]), no larger than a retraining shift, and no detectable difference under robust $z$ (0.014 [$-$0.005, 0.031]); against the sign-rule script, no difference is detectable with the best rankers (0.021 [$-$0.005, 0.047] and $-$0.025 [$-$0.072, 0.022]), and the outcome of other pairings depends on the rankers. Under Telemanom the best rankers show no strict-scorer difference against any script, and a small lead appears only against the plain script ranked by logistic regression or a heuristic (Section~\ref{sec:filtered}).
\item At equal yield, the fine-tuned model's coverage, compared with the gradient-boosted plain script, is within 0.02 in point estimate at the matched yield under robust $z$ ($-$0.014 [$-$0.033, 0.008]) and Telemanom (0.009 [$-$0.014, 0.038]), about 0.10 more under the oracle detector, and up to 0.15 more at 1--2 claims per event, except under Telemanom at 2 claims per event, where the model's gradient-boosted ranker covers fewer events ($-$0.134 [$-$0.183, $-$0.045]); the sign-rule script covers more events than the model under robust $z$ at 1 claim per event and under Telemanom at 1 and 2 claims per event (Section~\ref{sec:filtered}).
\item Citation-isolation ablations show that removing the citation instruction changes fixed-scorer precision little, although a few such differences are detectable; the gain in fixed-scorer precision comes mainly from the evidence table, and localization alone recovers much, but not all, of the gap between free text and the cited table (Section~\ref{sec:ablation}).
\item With our reimplementation of Telemanom's error smoothing and nonparametric threshold on per-channel LSTM forecasts, no system exceeds a fixed-scorer claim precision of 0.13, and the plain script's errors there come mostly from rows that run far past the gold intervals (Section~\ref{sec:detectors-results}).
\end{itemize}
Our contributions are a task definition and claim schema for evidence-cited, abstaining explanations of multichannel telemetry anomalies; a plain and a filtered copy script and a stricter scorer that any such system should be compared against; and a controlled comparison showing that, at full output and on event-macro precision against the plain script, prompting adds nothing on the strict scorer, and nothing on either scorer under the oracle and robust $z$ detectors, while fine-tuning the 7B model adds a fixed-scorer lead that, under the oracle detector, is comparable to a retraining shift.
At matched yield, across pairings of the two sides' rankers, including learned rankers on both sides, the fine-tuned model beats $K{=}4$, the weaker, target-shaped filtered script at this yield, under the oracle and robust $z$ detectors in every ranker pairing tried. Against the plain script the best rankers give a nominal, unadjusted per-event strict-scorer difference under the oracle detector, no larger than a retraining shift, and no detectable difference under robust $z$; against the sign-rule script, no strict-scorer difference is detectable with the best rankers, and the outcome of other pairings depends on the rankers used. Under Telemanom the best rankers show no strict-scorer difference against any script, and a small lead appears only in some pairings against the plain script.
The protocol history of the study, including deviations from its preregistration, is in Appendix~\ref{app:protocol}.

\section{Related Work}
\label{sec:related}

\paragraph{Spacecraft telemetry anomaly detection.}
\citet{hundman2018telemanom} detect spacecraft anomalies with LSTM forecasters and a nonparametric dynamic threshold, and we use a reimplementation of its error smoothing and nonparametric dynamic threshold.
\citet{kotowski2024esaadb} introduce the ESA benchmark for anomaly detection in satellite telemetry, our main data source, and \citet{ruszczak2023iccs,ruszczak2025opssat} study and publish the OPS-SAT benchmark.
This line of work stops at detection; we start from its output.

\paragraph{Language models and time series.}
Language models can forecast time series zero-shot \citep{gruver2023llmtime} but struggle to reason about them \citep{merrill2024tsreason}; \citet{zhou2025anomllm} ask whether they understand time series anomalies, and we use their synthetic generators, while \citet{alnegheimish2024sigllm} study them as detectors.
In our setting a numeric detector detects, and the model, or the script, only describes its output.

\paragraph{Data-to-text generation.}
Generating text from structured records is a long-standing task, classically split into content selection and surface realization \citep{reiter2000building}; \citet{liang2009semantic} learn which records a text describes, with weather forecasts as one domain, and \citet{wiseman2017challenges} show that neural data-to-document models copy less from the source and hallucinate more than template systems. Our scripts copy the detector's rows, so they test how much of the description needs generation at all.

\paragraph{Attribution, citation and abstention.}
Attribution and citation are evaluated for text sources \citep{rashkin2023ais,bohnet2022aqa,gao2023alce,lewis2020rag}; ours is a small numeric table, so checking a citation means comparing fields, and a deterministic copy of the table is a meaningful baseline.
Hallucination is surveyed by \citet{ji2023hallucination}, measured over atomic facts by \citet{min2023factscore} and detected through sample consistency by \citet{manakul2023selfcheckgpt}; our claims are already atomic and typed.
Selective prediction lets a model decline to answer \citep{geifman2017selective,kamath2020selective,kadavath2022know,wen2025abstention}; we rank claims by agreement across samples \citep{wang2023selfconsistency} and treat abstention on root causes as the desired behavior.

\section{Task and Systems}
\label{sec:method}

\subsection{Evidence Table and Claim Schema}
The input is one anomaly event: a window of multichannel telemetry and the output of a detector on that window, rendered as an evidence table.
Each row is one flagged deviation on one channel, with an identifier, the channel, start and end time, duration, direction (up, down or mixed), peak and mean-shift robust $z$-scores relative to the pre-event baseline, and the onset lag after the earliest onset in the table.

The output is a JSON list of claims.
Each claim has a type, a one-sentence text, a list of cited evidence identifiers and typed fields (channel, start and end time, direction, magnitude, ordering, confidence and a hedged flag).
An \texttt{observation} says that one channel deviated in an interval and direction; a \texttt{temporal\_relation} says that the onset on one channel precedes the onset on another; a \texttt{root\_cause\_hypothesis} names a possible physical cause; and an \texttt{abstain} claim says that the evidence does not support a root-cause attribution.
The prompt text is in Appendix~\ref{app:prompts}.

\subsection{Deterministic Scripts}
\label{sec:baseline}
\paragraph{Plain script.}
The plain script, which we call the baseline, uses no gold labels and no learned component.
For each evidence row it writes one \texttt{observation} claim that copies the row's channel, start and end time, direction and peak $z$ (as the magnitude) and cites that row.
When onsets differ, it adds one \texttt{temporal\_relation} claim stating that the channel of the earliest-onset row precedes the next distinct channel.
It always adds an \texttt{abstain} claim on the physical root cause.
If every row has $|$peak $z| < 3.0$, a threshold fixed before any scoring, it writes only the abstain claim.
It is scored on exactly the events and tables that the language models see. At matched yield we also order the scripts' claims with a ranker trained on development labels (Section~\ref{sec:filtered}), which adds a learned, label-dependent component to an otherwise fixed script.

\paragraph{Filtered script.}
\label{sec:filtered-def}
The fine-tuning targets (Appendix~\ref{app:lora}) copy evidence rows but keep a row only if the fixed scorer, reading gold labels, accepts it, keep at most the four strongest kept rows, and add at most one temporal relation.
The filtered script is the same builder with the gold-label test replaced by a deterministic row filter: a row is kept if its $|$peak $z|$ reaches a threshold and its duration stays under a cap, and rows labeled mixed in direction are either kept or dropped, a choice that is also tuned.
The threshold and the cap are chosen per detector on the development split only, by development precision under a coverage constraint (Appendix~\ref{app:filtered}).
We report three variants, all tuned before any test scoring: $K{=}4$, which keeps the target builder's cap of four rows and its temporal relation and is the structural analogue of the targets (its temporal relation uses detected onsets where the targets used gold ones); a free variant that also tunes the row cap and the temporal relation; and a sign-rule variant that may write a mixed row's direction as the sign of its peak $z$.
$K{=}4$ is the only variant whose structure matches the targets, and the sign rule rewrites a row, which the targets never do.
No variant was designated as primary before test scoring. All three are reported, and $K{=}4$ is used as the main comparison because its structure matches the targets, a choice made after test scoring.

\subsection{Language Model Conditions}
\paragraph{\tca{}.}
The model sees the evidence table, must cite the rows each claim relies on, and is told that telemetry alone cannot prove a physical root cause; it may emit an \texttt{abstain} claim, and any hypothesis it still offers must be hedged.
This is the main condition.
\paragraph{\tc{}.}
The same, but the abstention instruction is replaced by a request to explain the likely cause where possible.
\paragraph{Models.}
We use Qwen2.5-3B-Instruct and Qwen2.5-7B-Instruct \citep{qwen2025qwen25}, prompted and with LoRA \citep{hu2022lora} adapters fine-tuned on the chronological training split (LoRA v2, Appendix~\ref{app:lora}).
Inference is offline with vLLM \citep{kwon2023vllm}; for every prompt we draw 8 samples at temperature 0.7 and repeat the run with three sampling seeds.

\subsection{Detectors}
\label{sec:detectors}
The evidence table depends on the detector, and we use three.
\orc{} returns the gold anomaly intervals; it is a reference point, not a deployable system.
\rz{} flags samples whose robust $z$-score, scaled by the median absolute deviation of the baseline, exceeds 5 in absolute value, and merges them into intervals.
\tm{} reimplements Telemanom's error smoothing and nonparametric dynamic threshold on per-channel LSTM forecasts \citep{hundman2018telemanom}.
On the development split we also report \lstm{}, an LSTM forecaster with a static threshold.
Details are in Appendix~\ref{app:detectors}.

\section{Evaluation}
\label{sec:eval}

\subsection{Data}
We use Mission1 and Mission2 of the ESA Anomaly Dataset \citep{kotowski2024esaadb}, version 2 \citep{decanio2025esadata}, and multichannel synthetic series from the generators of \citet{zhou2025anomllm}.
Events are split by time, not at random.
The test set has 300 events: 197 from Mission2, 54 from Mission1 and 49 synthetic series.
An event window contains up to five gold channels and four distractor channels from the same mission, so that a model can be wrong about which channel is anomalous.
A window whose evidence table is empty has nothing to cite and is not scored for that detector, which leaves 292 events under \orc{}, 265 under \rz{} and 294 under \tm{}.

The test windows are a post-hoc rebuild of the original locked test split with its frozen configuration; regenerated aggregate results on them agree with all 28 primary cells of the original test within its 95\% intervals, and the fine-tuned models are retrained adapters (Appendix~\ref{app:protocol}).

\subsection{Scorers}
\paragraph{Fixed scorer.}
The scorer of our earlier study reads only the gold labels and the raw signal.
An \texttt{observation} is fully correct if its channel is a gold anomalous channel of the event, both timestamps fall inside that channel's gold interval extended by a dataset tolerance, and its direction agrees with the direction computed from the raw signal.
A \texttt{temporal\_relation} is fully correct if both channels are gold channels and the first has the strictly earlier gold onset.
An unhedged \texttt{root\_cause\_hypothesis} is always incorrect, because the labels carry no cause.
Hedged hypotheses and abstain claims are excluded from precision.
The claims of the 8 samples of a prompt are clustered by type, channel, direction and time bucket, where the bucket width is the dataset tolerance, 300\,s for ESA events and 10\,s for synthetic series, and each cluster contributes one representative, the claim from the earliest sample that contains the cluster.

\paragraph{Strict scorer.}
The fixed scorer does not check magnitudes or citations, and it never reads the claim sentence.
The strict scorer marks a claim correct only if it is fully correct under the fixed scorer and passes three further checks: (a) for an observation, the absolute value of its magnitude lies between 0.5 and 2.0 times the absolute value of the matched evidence row's peak $z$ and its sign does not contradict the direction; (b) every cited identifier exists and at least one cited row supports the claim; and (c) the channel, timestamps, direction and any stated magnitude in the sentence agree with the JSON fields.
The specification was written and frozen before any output was scored with it; one channel-name bug in check (c) was fixed after the first scoring of the baseline, which raised the baseline's strict precision (Appendix~\ref{app:strict}).
A second bug, in the temporal-order rule of check (c), was found after scoring and fixed after all outputs had been scored; it changes the strict verdict of 288 prompted-model claims and none of the fine-tuned models' or scripts' (Appendix~\ref{app:strict}).
Appendix~\ref{app:example} walks through one test window, the claims each system wrote for it and how each check scores them.

\subsection{Metrics and Statistics}
Claim precision is the fraction of eligible clustered claims that are correct, computed per event, averaged over seeds and then over events; we call this event-macro precision. Micro precision instead pools all eligible clustered claims, so that events with more claims weigh more.
Yield is the number of eligible clustered claims per event.
Coverage is the share of scored events with at least one eligible clustered claim, computed per run and, for the models, averaged over seeds, so that it describes a single run, as it does for a script.
We compare an arm with the baseline by a paired event bootstrap on the events where both have a defined precision, which for a model means at least one eligible claim in at least one seed (2000 resamples, percentile 95\% interval), and we give the number of paired events $n$ with every paired comparison.
Under \orc{} the baseline's weak-evidence rule leaves some events with only an abstain claim (Section~\ref{sec:script}), so the paired comparison uses fewer events than the marginal one; a paired gain is therefore measured only on the events where both arms write at least one eligible claim. The models' own coverage under \orc{} is at least 0.995 (Table~\ref{tab:marginal}).
Because a model can raise precision by saying less, we also compare arms at matched yield, ranking each model's claims by agreement across its 8 samples \citep{wang2023selfconsistency} and keeping whole agreement levels, with linear interpolation between adjacent levels, until the arm's mean yield equals that of the script it is compared with. For the scripts, Section~\ref{sec:filtered} uses two orderings, $|$peak $z|$ and a development-trained ranker; a script thinned event by event keeps at most the model's seed-averaged, possibly fractional, kept count in each event, and its coverage is the event mean of $\min(c_i, 1)$, where $c_i$ is the number of claims it keeps in event $i$.
The comparison family is 24 paired tests per scorer (two conditions, four models, three detectors). With two-sided bootstrap $p$-values from the same resamples and Holm's correction within each scorer's family, every comparison whose unadjusted interval excludes zero stays significant at 0.05: 21 of 24 on the fixed scorer and 20 of 24 on the strict scorer. The fine-tuned 7B model's fixed-scorer \orc{} lead has an adjusted $p$ of 0.028.

\section{Results}
\label{sec:results}

\subsection{The Plain Script Is a Strong Baseline}
\label{sec:script}
On the test split the deterministic baseline reaches a fixed-scorer precision of 0.719 [0.689, 0.750] under \orc{}, 0.450 [0.414, 0.486] under \rz{} and 0.088 [0.067, 0.111] under \tm{} (Table~\ref{tab:baseline}).
Under the strict scorer it keeps almost all of it: 0.714, 0.449 and 0.085.
Its citations are valid and its sentences agree with its fields by construction, and its magnitudes pass check (a) for at least 0.995 of claims.
Under the real detectors a row on the wrong channel or interval is copied faithfully into a wrong claim.
Under \orc{} every row is a gold interval on a gold channel, so all of the baseline's fixed-scorer errors are direction errors: of its 1,372 eligible test claims, 396 fail, all of them observations, and 342 of those (86\%) copy a row whose table direction is mixed while the raw signal moves clearly up or down, which the fixed scorer does not accept.
These rows account for 0.245 of the 0.281 gap to perfect precision; the remaining failures have a raw direction that is undefined or flat (41) or contradicts the row's sign (10, plus 3 rows whose raw signal is mixed with the opposite peak), and the strict scorer adds only 6 magnitude failures.
Its coverage under \orc{} is 0.880, because its weak-evidence rule leaves 35 events with only an abstain claim.

\begin{table}[t]
\centering
\small
\begin{tabular}{llccccc}
\toprule
Split & Detector & \shortstack{scored\\ events} & Fixed precision & Strict precision & Yield & Coverage \\
\midrule
Test & \orc{} & 292 & 0.719 [0.689, 0.750] & 0.714 [0.683, 0.746] & 4.699 & 0.880 \\
Test & \rz{} & 265 & 0.450 [0.414, 0.486] & 0.449 [0.413, 0.484] & 6.985 & 1.000 \\
Test & \tm{} & 294 & 0.088 [0.067, 0.111] & 0.085 [0.064, 0.107] & 5.024 & 0.993 \\
\midrule
Dev & \orc{} & 217 & 0.725 [0.688, 0.759] & 0.724 [0.688, 0.759] & 4.599 & 0.829 \\
Dev & \rz{} & 189 & 0.448 [0.405, 0.490] & 0.447 [0.405, 0.489] & 6.704 & 1.000 \\
Dev & \tm{} & 222 & 0.083 [0.060, 0.106] & 0.082 [0.059, 0.106] & 4.608 & 1.000 \\
\bottomrule
\end{tabular}
\caption{Deterministic baseline. Event-macro claim precision with 95\% event-bootstrap intervals, eligible clustered claims per event (yield), and the share of events with at least one eligible claim (coverage, per run; for the models in Table~\ref{tab:marginal} it is averaged over seeds).}
\label{tab:baseline}
\end{table}

\subsection{Small Leads over the Plain Script: the Fine-Tuned 7B Model, and Every Model Under Telemanom on the Fixed Scorer}
\label{sec:primary}
Table~\ref{tab:primary} gives the paired differences between each model under \tca{} and the plain script.
On the fixed scorer the fine-tuned 7B model is ahead under all three detectors: by 0.028 [0.008, 0.048] under \orc{} ($n = 256$), 0.057 [0.037, 0.077] under \rz{} ($n = 261$) and 0.036 [0.024, 0.047] under \tm{} ($n = 289$).
On the strict scorer its lead is 0.048 [0.029, 0.069] under \rz{}, while under \orc{} (0.011 [$-$0.009, 0.031]) and \tm{} (0.004 [$-$0.005, 0.014]) the interval includes zero.
Under \tm{} the other three models are also ahead on the fixed scorer, by 0.020 to 0.028 ($n = 292$), so a fixed-scorer lead there is not specific to fine-tuning; on the strict scorer all three are behind (Section~\ref{sec:detectors-results}).

The margin is small, and under \orc{} it is fragile: without the abstention instruction the fixed-scorer difference is 0.017 [$-$0.002, 0.037] ($n = 257$, Table~\ref{tab:tc}), and on the development split it is 0.019 [$-$0.008, 0.047] ($n = 180$, Table~\ref{tab:dev}), both intervals including zero.
Its \rz{} strict-scorer lead over the plain script, by contrast, replicates without the abstention instruction (0.039 [0.022, 0.057], $n = 265$) and on development (0.065 [0.038, 0.092], $n = 186$).
The fine-tuned 7B model writes fewer claims than the prompted 7B model (5.372 against 9.384 eligible claims per event under \orc{}), but not fewer than the baseline (4.699), so under \orc{} its fixed-scorer lead is unlikely to be an effect of saying less: at the baseline's yield its micro precision (a point estimate) is 0.763 on the fixed scorer and 0.743 on the strict scorer, against 0.711 and 0.707 for the baseline (Table~\ref{tab:matched}).
Under \rz{}, the only detector where it leads on the strict scorer, it writes fewer claims than the baseline (5.761 against 6.985), so the model cannot be brought to the script's yield. Thinning the plain script instead, by $|$peak $z|$ to 4.07 claims per event, raises its strict micro precision from 0.413 to 0.465, and the model still leads it by 0.099 [0.073, 0.125]; ordered instead by the development-trained ranker of Section~\ref{sec:filtered} and thinned to the same yield, the plain script is ahead of the model, ranked by agreement, by 0.054 [0.032, 0.078]; when the model is also ranked by its gradient-boosted ranker, no difference is detectable ($-$0.008 [$-$0.028, 0.013]).
Under \tm{}, at the baseline's yield, it is ahead on the fixed scorer (0.113 against 0.087) but behind on the strict one (0.078 against 0.086).

\begin{table}[t]
\centering
\small
\setlength{\tabcolsep}{4pt}
\begin{tabular}{llccc}
\toprule
Detector & Model & $n$ & Fixed scorer & Strict scorer \\
\midrule
\orc{} & 3B & 257 & $-$0.268 [$-$0.290, $-$0.247] & $-$0.370 [$-$0.395, $-$0.346] \\
 & 7B & 257 & $-$0.143 [$-$0.165, $-$0.121] & $-$0.574 [$-$0.607, $-$0.540] \\
 & 3B + LoRA v2 & 257 & $-$0.032 [$-$0.046, $-$0.018] & $-$0.044 [$-$0.060, $-$0.029] \\
 & 7B + LoRA v2 & 256 & 0.028 [0.008, 0.048] & 0.011 [$-$0.009, 0.031] \\
\midrule
\rz{} & 3B & 265 & $-$0.113 [$-$0.137, $-$0.090] & $-$0.231 [$-$0.257, $-$0.206] \\
 & 7B & 265 & $-$0.029 [$-$0.050, $-$0.008] & $-$0.361 [$-$0.393, $-$0.329] \\
 & 3B + LoRA v2 & 265 & $-$0.010 [$-$0.023, 0.003] & $-$0.020 [$-$0.033, $-$0.007] \\
 & 7B + LoRA v2 & 261 & 0.057 [0.037, 0.077] & 0.048 [0.029, 0.069] \\
\midrule
\tm{} & 3B & 292 & 0.028 [0.010, 0.045] & $-$0.050 [$-$0.065, $-$0.035] \\
 & 7B & 292 & 0.020 [0.007, 0.033] & $-$0.065 [$-$0.085, $-$0.046] \\
 & 3B + LoRA v2 & 292 & 0.027 [0.016, 0.038] & $-$0.010 [$-$0.017, $-$0.005] \\
 & 7B + LoRA v2 & 289 & 0.036 [0.024, 0.047] & 0.004 [$-$0.005, 0.014] \\
\bottomrule
\end{tabular}
\caption{Test split, \tca{}. Claim precision of each model minus the deterministic baseline, paired over the $n$ common events, with the unadjusted 95\% event-bootstrap interval. Models are Qwen2.5-Instruct. Intervals are unadjusted; Holm-adjusted significance is in Section~\ref{sec:eval}.}
\label{tab:primary}
\end{table}

\begin{table}[t]
\centering
\small
\begin{tabular}{lcccc}
\toprule
Arm & Yield & Fixed, micro & Fixed at baseline yield & Strict at baseline yield \\
\midrule
Baseline & 4.699 & 0.711 & 0.711 & 0.707 \\
3B & 8.557 & 0.442 & 0.537 & 0.411 \\
7B & 9.384 & 0.564 & 0.677 & 0.115 \\
3B + LoRA v2 & 6.192 & 0.676 & 0.704 & 0.683 \\
7B + LoRA v2 & 5.372 & 0.730 & 0.763 & 0.743 \\
\bottomrule
\end{tabular}
\caption{Test split, \orc{}, \tca{}: micro claim precision of all eligible claims and at the baseline's yield, with claims ranked by agreement across the 8 samples. Point estimates, unpaired, with no interval; the baseline's yield is 4.699 claims per event.}
\label{tab:matched}
\end{table}

\subsection{Three Development-Tuned Filtered Scripts, at Full Output and at Matched Yield}
\label{sec:filtered}
\begin{table}[t]
\centering
\small
\setlength{\tabcolsep}{4pt}
\begin{tabular}{llcccccc}
\toprule
 & & \multicolumn{3}{c}{Filtered script} & & \multicolumn{2}{c}{7B + LoRA v2 $-$ filtered} \\
\cmidrule(lr){3-5}\cmidrule(lr){7-8}
Detector & Variant & Fixed & Strict & Yield & $n$ & Fixed scorer & Strict scorer \\
\midrule
\orc{} & $K{=}4$ & 0.734 & 0.734 & 3.76 & 268 & 0.028 [0.006, 0.051] & 0.011 [$-$0.012, 0.033] \\
 & free & 0.742 & 0.740 & 4.63 & 268 & 0.019 [0.001, 0.038] & 0.004 [$-$0.015, 0.024] \\
 & sign rule & 0.815 & 0.813 & 4.25 & 250 & $-$0.049 [$-$0.082, $-$0.019] & $-$0.065 [$-$0.099, $-$0.034] \\
\midrule
\rz{} & $K{=}4$ & 0.479 & 0.479 & 4.07 & 258 & 0.034 [0.009, 0.061] & 0.024 [$-$0.002, 0.051] \\
 & free & 0.431 & 0.431 & 0.96 & 253 & 0.081 [0.026, 0.137] & 0.071 [0.015, 0.127] \\
 & sign rule & 0.625 & 0.625 & 1.87 & 253 & $-$0.111 [$-$0.158, $-$0.062] & $-$0.121 [$-$0.168, $-$0.073] \\
\midrule
\tm{} & $K{=}4$ & 0.104 & 0.100 & 3.69 & 289 & 0.022 [0.008, 0.035] & $-$0.009 [$-$0.021, 0.001] \\
 & free & 0.106 & 0.103 & 2.95 & 289 & 0.019 [0.004, 0.034] & $-$0.012 [$-$0.025, 0.001] \\
 & sign rule & 0.102 & 0.099 & 2.95 & 289 & 0.020 [0.003, 0.036] & $-$0.012 [$-$0.026, 0.003] \\
\bottomrule
\end{tabular}
\caption{Test split, \tca{}. Development-tuned filtered scripts: event-macro claim precision and yield of each variant, and the fine-tuned 7B model minus the script, paired over the $n$ common events with unadjusted 95\% event-bootstrap intervals. $K{=}4$ has the shape of the fine-tuning targets, the free variant also tunes the row cap and the temporal relation, and the sign rule may write a mixed row's direction as the sign of its peak $z$.}
\label{tab:filtered}
\end{table}

Table~\ref{tab:filtered} compares the fine-tuned 7B model with each filtered script on both scorers under every detector.

\paragraph{$K{=}4$.}
Against the filter with the shape of the model's own training targets, the model keeps a fixed-scorer lead of 0.028 [0.006, 0.051] under \orc{} ($n = 268$), 0.034 [0.009, 0.061] under \rz{} ($n = 258$) and 0.022 [0.008, 0.035] under \tm{} ($n = 289$), but on the strict scorer every interval includes zero: 0.011 [$-$0.012, 0.033], 0.024 [$-$0.002, 0.051] and $-$0.009 [$-$0.021, 0.001]. This is an absence of evidence, not equivalence: under \rz{} the interval still allows a strict lead of 0.051.
The model's \rz{} strict-scorer lead of 0.048 over the plain script falls to 0.024 against a filter that needs no test labels, no training and no GPU, although that filter writes fewer claims (4.07 against 5.76 per event).
\paragraph{Free variant.}
This variant also tunes the row cap and the temporal relation.
Under \orc{} and \tm{} it behaves like $K{=}4$: the model leads on the fixed scorer by 0.019 [0.001, 0.038] ($n = 268$) and 0.019 [0.004, 0.034] ($n = 289$), and the strict intervals include zero (0.004 [$-$0.015, 0.024] and $-$0.012 [$-$0.025, 0.001]).
Under \rz{} it keeps a single row per event, scores 0.556 on development but 0.431 on test and writes about one claim per event, and the model leads it by 0.081 [0.026, 0.137] on the fixed scorer and 0.071 [0.015, 0.127] on the strict scorer ($n = 253$).

\paragraph{Sign rule.}
Since most of the plain script's errors under \orc{} are mixed rows (Section~\ref{sec:script}), this variant asks whether a script that resolves mixed rows by the sign of their peak $z$ closes that gap; it also differs from $K{=}4$ in its width and row caps and in its use of temporal relations, so the comparison tests the whole variant, not the direction rule alone.
It does: under \orc{} it is ahead of the fine-tuned 7B model by 0.049 [0.019, 0.082] on the fixed scorer and 0.065 [0.034, 0.099] on the strict scorer ($n = 250$), and under \rz{} by 0.111 [0.062, 0.158] and 0.121 [0.073, 0.168] ($n = 253$).
Under \tm{} the model leads it by 0.020 [0.003, 0.036] on the fixed scorer, and the strict interval includes zero ($-$0.012 [$-$0.026, 0.003], $n = 289$).
The rule aligns the script with the fixed scorer's own direction definition, and the script writes fewer claims than the model (4.25 against 5.37 per event under \orc{}, 1.87 against 5.76 under \rz{}) on fewer events (coverage 0.860 against 0.995 under \orc{}), so part of the gap may come from saying less. The matched-yield paragraph below returns to this: with $|$peak $z|$ ranking, no difference from the model is detectable under \orc{} when the variant is thinned to $K{=}4$'s yield, and the model leads under \rz{} at the variant's own yield, while with the development-trained ranker the variant is ahead under \orc{} and \rz{} when the model is ranked by agreement, and no difference is detectable when both sides use gradient boosting.

Every selected filter among the three variants uses a duration cap and no strength threshold, and some also cap the number of rows. None of them drops mixed rows, because on development dropping them raises precision only by abstaining on most events.
These comparisons are not corrected for multiplicity, and we did not compare the model with the filtered scripts on development, which was used to tune them.

\paragraph{Matched yield.}
The model writes more claims than $K{=}4$ (5.37 against 3.76 per event under \orc{}, 5.76 against 4.07 under \rz{}), so we also compare them at equal yield (Table~\ref{tab:matched-control}).
The model's claims are ranked by agreement across its 8 samples, as in Section~\ref{sec:eval}.
A script writes one output, so we rank its observations within each event by $|$peak $z|$, strongest first, give the observation of rank $r$ the score $1/r$ and a temporal relation the score $1/(r_{\mathrm{w}} + 0.5)$, where $r_{\mathrm{w}}$ is the rank of the weaker of its two rows, so that it falls just after that row, and thin it with the same code.
In the comparison with equal overall yield, the model is thinned to $K{=}4$'s yield and $K{=}4$ stays at full output: on strict micro precision the model is ahead by 0.078 [0.053, 0.101] under \orc{} and 0.094 [0.066, 0.122] under \rz{}, and no difference is detectable under \tm{} ($-$0.003 [$-$0.015, 0.010]). On event-macro strict precision the same three differences are 0.077 [0.053, 0.101], 0.117 [0.089, 0.145] and 0.000 [$-$0.017, 0.017], so the result does not depend on pooling claims across events.
As a second check, $K{=}4$ is also thinned, event by event, to the model's kept count; on events where the script has fewer rows than that count it keeps them all (111 events under \orc{} and \rz{}, 133 under \tm{}), so it ends with fewer claims per event than the model (3.25 against 3.76 under \orc{}).
The model is then ahead by 0.074 [0.048, 0.103] under \orc{} ($n = 292$) and 0.085 [0.055, 0.117] under \rz{} ($n = 265$), and no difference is detectable under \tm{} (0.003 [$-$0.009, 0.015], $n = 294$).
On event-macro strict precision the same three differences are 0.092 [0.062, 0.123], 0.126 [0.093, 0.160] and 0.011 [$-$0.005, 0.029].

Thinning by $|$peak $z|$ helps the scripts little. Under \orc{} the plain script's strict micro precision falls from 0.707 at full output to 0.686 at 3.76 claims per event and to 0.572 at 0.92; under \rz{} it rises from 0.413 to 0.465 at 4.07 and then falls to 0.392 at 0.96. Thinned to $K{=}4$'s yield, the plain script trails the model by 0.116 [0.093, 0.139] under \orc{} and 0.099 [0.073, 0.125] under \rz{}.
The model's agreement, by contrast, is informative: under \orc{} its strict micro precision rises from 0.802 at 3.76 claims per event to 0.914 at 0.92, and against development-tuned scripts that keep at most one row per event its lead is 0.290 [0.231, 0.350] under \orc{} and 0.399 [0.333, 0.461] under \rz{}, the latter against the free variant, which scored 0.556 on development and 0.431 on test. At one claim per event, the plain script ordered by the development-trained ranker instead leads the model, ranked by agreement, by 0.059 [0.023, 0.095] under \orc{} and 0.063 [0.007, 0.117] under \rz{} (Table~\ref{tab:yield}).
The exception is again the sign rule under \orc{}: thinned to $K{=}4$'s yield, no difference from the model is detectable (0.001 [$-$0.036, 0.035]), and at its own yield of 4.25 it is ahead (0.037 [0.004, 0.070]); under \rz{} it writes 1.87 claims per event, and at that yield the model leads it by 0.153 [0.104, 0.204].
Under \tm{} thinning raises $K{=}4$'s strict micro precision slightly, from 0.093 at full output to between 0.099 and 0.102 at two to three claims per event, and at one claim per event the model leads $K{=}4$ thinned by $|$peak $z|$ by 0.047 [0.005, 0.092] and the separately tuned $K{=}1$ script by 0.061 [0.018, 0.108], while the plain script ordered by the development-trained ranker is ahead of the model, ranked by agreement, there by 0.168 [0.090, 0.249].
The matched-yield comparison was designed and run after test scoring, and the model's ranking costs 8 generations per prompt, where a script needs none. None of these comparisons is corrected for multiplicity, and Table~\ref{tab:matched-control} shows a subset of the arms run.

\paragraph{A development-trained script ranker, with the model ranked by agreement.}
After the comparison above had been scored, we gave the scripts a ranking with information comparable to the model's agreement.
Rankers are fitted on the development split only, never on test, with each script claim's strict-scorer verdict as the label and gold-free row features as input: $|$peak $z|$ and its rank within the event, $|$mean-shift $z|$, shift ratio, sign agreement and mixedness, duration, number of samples, onset lag and rank, channel rank, rows per channel, numbers of rows and channels, and the dataset.
Strict development verdicts thus supervise the ranker directly, while the model's fine-tuning targets were selected with the fixed scorer; both sides use gold labels.
We compared logistic regression ($C = 10$), histogram-based gradient boosting (depth 3, 150 iterations), the best single feature and a sign-consistency score, with hyperparameters chosen by grouped five-fold cross-validation on development; gradient boosting has the best development criterion for all three scripts (Appendix~\ref{app:ranker}), and we report it below.
Thinned to the same overall yield as the model (Table~\ref{tab:global}), the ranked plain script is ahead of the model under \rz{} by 0.054 [0.032, 0.078], no difference is detectable under \orc{} (the script is ahead by 0.040 [$-$0.005, 0.092]), and the ranked sign-rule variant is ahead under \orc{} by 0.087 [0.046, 0.124].
Thinning each script event by event to at most the model's kept count (Table~\ref{tab:ranker}) leaves the scripts with fewer claims per event than the model; it also removes the model's lead over the plain script, though the script's advantage under \rz{} is no longer detectable ($-$0.004 [$-$0.021, 0.014] under \orc{}, $-$0.010 [$-$0.029, 0.009] under \rz{}, model minus script), and the sign-rule variant is ahead under \orc{} by 0.066 [0.032, 0.100]. Under \rz{} the capped sign-rule variant keeps only 1.79 claims per event against the model's 4.07, and is ahead of the agreement-ranked model by 0.072 [0.025, 0.118]; when instead the model is thinned by agreement to the variant's own full yield of 1.87, the model leads the unthinned variant by 0.153 [0.104, 0.204] (Table~\ref{tab:matched-control}).
With logistic regression as the ranker, the model keeps a lead over the plain script under \rz{} (0.027 [0.009, 0.045], per event), so the result depends on a strong ranker; under \orc{} no difference is detectable with either (0.012 [$-$0.009, 0.032] with logistic regression).
These comparisons rank the scripts with a learned ranker but the model only by agreement, so we then fitted learned rankers for the model as well.

\paragraph{Learned rankers on both sides.}
We fitted logistic regression and gradient boosting to the fine-tuned 7B model's claims with a protocol close to that used for the scripts: strict-scorer verdicts as labels and the same grouped five-fold out-of-fold selection on development. The inputs are the scripts' 18 gold-free row features of the cited row, plus the claim's agreement count, a temporal-relation flag, the number of cited ids, a flag for having a row, and the log of the absolute claimed $z$. The development data are the model's 9{,}854 development claims over 223 events. On the out-of-fold development criterion, agreement scores 0.545, logistic regression 0.554 and gradient boosting 0.585, so gradient boosting is the model's best ranker, as it is for every script. For the model's learned rankers, the oracle and robust $z$ development claims come from the 23 November development run and the Telemanom claims from the 15 December ablation development run of the same retrained adapter, generated with the same evidence tables, prompts and sampling settings; both runs use the development split only. The Telemanom development claims come from the Telemanom reimplementation used on test.
We pair each of the model's three rankings (agreement, logistic regression, gradient boosting) with each of three script rankings (logistic regression, gradient boosting, the best single heuristic), nine pairings per script and detector (Tables~\ref{tab:pairings}, \ref{tab:dependence}, \ref{tab:allpair} and~\ref{tab:allpair-tm}).
Against $K{=}4$, the weaker comparator at this yield, the model leads under \orc{} and \rz{} on the strict scorer in all nine pairings per event, where each script event is capped at the model's kept count, and under each of its three rankings with global thinning, where $K{=}4$ stays at full output and the script's ranking does not change it; with the best ranker on each side, the per-event strict lead is 0.081 [0.057, 0.104] under \orc{} and 0.059 [0.032, 0.088] under \rz{}. Per-event matching is not equal yield, because a script keeps all its rows on events where it has fewer than the model's count: with the best rankers, $K{=}4$ keeps 3.14 claims per event against the model's 3.76 under \orc{} and 3.32 against 4.07 under \rz{}. Global thinning to $K{=}4$'s full yield equalizes the overall yield, and there the strict lead is larger, 0.172 [0.145, 0.197] and 0.140 [0.110, 0.171]. The per-event cap also leaves the other scripts below the model's yield: with the best rankers, the capped plain script keeps 3.32 against 3.76 and 4.02 against 4.07 claims per event, and the capped sign-rule variant 3.13 against 3.76 and 1.76 against 4.07. With global thinning, the best-against-best differences from the plain script are 0.054 [0.000, 0.099] under \orc{}, with a lower bound that rounds to 0.000, and $-$0.008 [$-$0.028, 0.013] under \rz{}, and from the sign-rule variant 0.007 [$-$0.026, 0.046] under \orc{}; under \rz{} the sign-rule variant cannot reach $K{=}4$'s yield.
Against the plain script, the best rankers on both sides give a nominal, unadjusted per-event strict difference under \orc{}, 0.017 [0.002, 0.033], no larger than a retraining shift, and leave no detectable difference under \rz{}, 0.014 [$-$0.005, 0.031]. Other pairings differ: under \rz{}, logistic regression against logistic regression gives the model a lead of 0.035 [0.017, 0.052] per event. Per event, the plain script is never detectably ahead of the model in any pairing; with global thinning under \rz{}, it is ahead when it is ranked by gradient boosting and the model by agreement (0.054 [0.032, 0.078]) or logistic regression (0.035 [0.017, 0.059]).
Against the sign-rule variant, the best rankers again leave no detectable difference (0.021 [$-$0.005, 0.047] under \orc{}, $-$0.025 [$-$0.072, 0.022] under \rz{}, per event); under \orc{}, when the model is ranked by agreement or logistic regression, the variant is ahead if it is ranked by logistic regression or gradient boosting (for example, 0.066 [0.032, 0.100] and 0.048 [0.020, 0.079] per event), and no difference is detectable against its heuristic ranking; when the model is ranked by gradient boosting, the model leads against the variant's logistic-regression ranking (0.030 [0.002, 0.057]) and heuristic ranking (0.053 [0.023, 0.080]). Under \rz{}, per event, the variant is ahead of the agreement-ranked model with every script ranking (0.066 to 0.072), and no difference is detectable when the model uses either learned ranker.
Under \tm{}, the best rankers on both sides show no strict-scorer difference against any script, and no difference is detectable in any pairing against $K{=}4$ or the sign-rule variant. Against the plain script, a small model lead appears in some pairings: logistic regression against logistic regression gives 0.010 [0.001, 0.018] per event and 0.022 [0.007, 0.036] with global thinning, logistic regression against the heuristic gives 0.013 [0.003, 0.025] per event, and gradient boosting against logistic regression gives 0.029 [0.013, 0.044] with global thinning; with global thinning, the plain script ranked by the heuristic is ahead of the agreement-ranked model by 0.015 [0.002, 0.029].
Under \tm{}, the model's gradient-boosted ranker raises its strict precision at the matched yield to 0.106, from 0.090 with agreement. On the fixed scorer, some of these comparisons differ: with the best rankers on both sides, the model leads the plain script by 0.029 [0.014, 0.045] and the sign-rule variant by 0.038 [0.013, 0.063] under \orc{}, per event.
With the model ranked by agreement, the ranked $K{=}4$ script, thinned per event, still trails the model by 0.039 [0.015, 0.063] under \orc{} and 0.040 [0.011, 0.070] under \rz{}, and $K{=}4$ is a weaker comparator than the ranked plain script at the same yield; with the best rankers on both sides, the model leads $K{=}4$ under \orc{} and \rz{}, and its lead over the plain script is small under \orc{} and not detectable under \rz{}.

\begin{figure}[t]
\centering
\includegraphics[width=\linewidth]{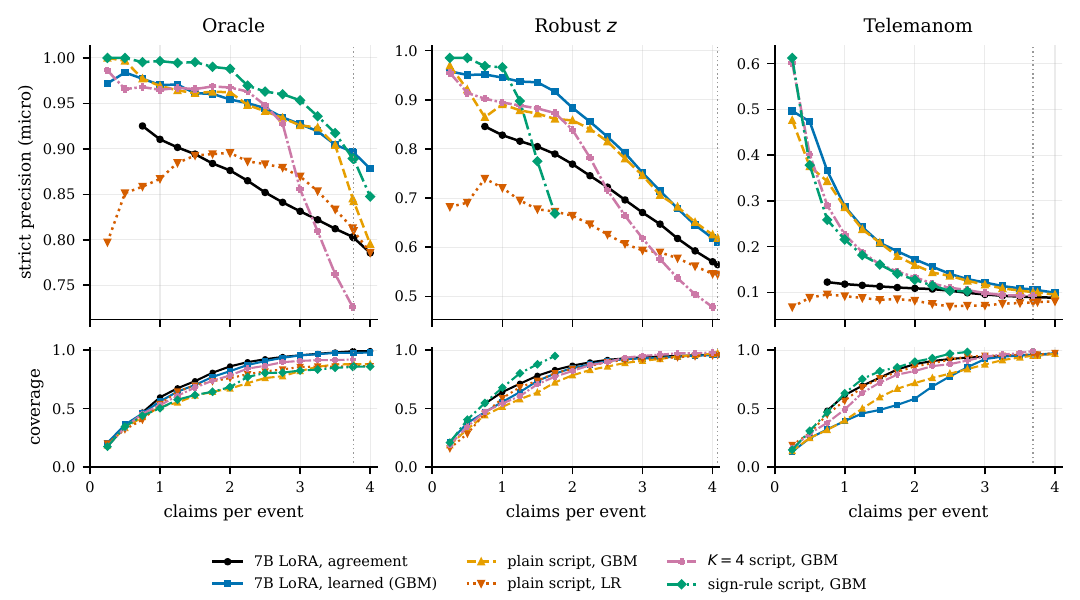}
\caption{Test split, \tca{}, post hoc. Strict micro precision (top) and coverage (bottom) against yield (claims per event), one column per detector, for the fine-tuned 7B model ranked by agreement and by its learned gradient-boosted (GBM) ranker, the plain script ranked by GBM and by logistic regression (LR), the $K{=}4$ script ranked by GBM, and the sign-rule script ranked by GBM. The dotted line marks $K{=}4$'s full yield, the matched yield. Each precision panel has its own vertical scale. The agreement curve starts at the model's lowest attainable yield.}
\label{fig:yield}
\end{figure}

Figure~\ref{fig:yield} traces strict micro precision and coverage across yields, with the values for the model ranked by agreement in Table~\ref{tab:yield}. With the model ranked by agreement, the GBM-ranked plain script has the higher strict micro precision at every tested yield the model can reach under \orc{} and \rz{} (intervals exclude zero from 0.75 to 3.5 claims per event under \orc{}), and the ranked $K{=}4$ script is ahead of the model at lower yields (by 0.091 [0.061, 0.124] at 2.0 claims per event under \orc{}) and behind it only at the higher yields tested. Under \tm{}, neither the GBM-ranked plain script nor $K{=}4$ differs detectably from the agreement-ranked model at the matched yield, but the ranked plain script is ahead at lower yields (by 0.051 [0.015, 0.090] at 2.0).
With the best ranker on each side and global thinning (Table~\ref{tab:coverage}), the model's coverage minus that of the gradient-boosted plain script at the matched yield is $-$0.014 [$-$0.033, 0.008] under \rz{}, 0.009 [$-$0.014, 0.038] under \tm{} and 0.097 [0.057, 0.140] under \orc{}; the plain script's coverage under \orc{} at this yield (0.880) equals its coverage at full output (Section~\ref{sec:script}). The largest best-against-best gap in the model's favor at 1--2 claims per event is 0.150 [0.105, 0.184], under \orc{} at 2.0. Under \tm{}, the model's gradient-boosted ranker keeps few events at low yields, and at 2.0 claims per event its coverage is below that of the gradient-boosted plain script by 0.134 [0.045, 0.183]. Under \rz{} at 1 claim per event, the sign-rule script covers more events than the model (0.679 against 0.557). Below the matched yield, with both sides ranked by gradient boosting or both by logistic regression (Table~\ref{tab:below}), the model leads $K{=}4$ at every yield under \rz{}; under \tm{}, its best-against-best leads over $K{=}4$ and over the sign-rule script come with lower coverage at 1 and 2 claims per event, with gaps from $-$0.099 to $-$0.317, while at 3 claims per event the coverage gap against $K{=}4$ is not distinguishable from zero ($-$0.021 [$-$0.083, +0.015]). Under \orc{}, the best-against-best strict difference from $K{=}4$ is 0.005 [$-$0.014, 0.023] at 1 claim per event and $-$0.013 [$-$0.030, 0.002] at 2, so no lead over $K{=}4$ is detectable at those yields (Table~\ref{tab:below}).
With the model ranked by agreement, resampling events within Mission1, Mission2 and the synthetic series changes the strict-scorer significance of none of the per-event ranker comparisons, of the model's differences from $K{=}4$ at matched yield, or of the micro full-output contrasts (Appendix~\ref{app:ranker}).

\begin{table}[t]
\centering
\footnotesize
\setlength{\tabcolsep}{4pt}
\begin{tabular}{llrrrl}
\toprule
Detector & Script (ranker) & Claims/event & Coverage & Strict & $\Delta$ strict (LoRA$-$script) [95\% CI] \\
\midrule
\orc{} & 7B + LoRA v2 (agreement) & 3.76 & 0.992 & & \\
 & plain (GBM) & 3.41 & 0.872 & 0.806 & $-$0.004 [$-$0.021, +0.014] \\
 & $K{=}4$ (GBM) & 3.25 & 0.918 & 0.763 & +0.039 [+0.015, +0.063] \\
 & sign-rule (GBM) & 3.16 & 0.856 & 0.868 & $-$0.066 [$-$0.100, $-$0.032] \\
\midrule
\rz{} & 7B + LoRA v2 (agreement) & 4.07 & 0.966 & & \\
 & plain (GBM) & 4.03 & 0.966 & 0.575 & $-$0.010 [$-$0.029, +0.009] \\
 & $K{=}4$ (GBM) & 3.46 & 0.962 & 0.524 & +0.040 [+0.011, +0.070] \\
 & sign-rule (GBM) & 1.79 & 0.943 & 0.636 & $-$0.072 [$-$0.118, $-$0.025] \\
\midrule
\tm{} & 7B + LoRA v2 (agreement) & 3.69 & 0.962 & & \\
 & plain (GBM) & 3.61 & 0.962 & 0.091 & $-$0.001 [$-$0.010, +0.009] \\
 & $K{=}4$ (GBM) & 3.25 & 0.962 & 0.095 & $-$0.005 [$-$0.015, +0.006] \\
 & sign-rule (GBM) & 2.70 & 0.962 & 0.098 & $-$0.009 [$-$0.024, +0.008] \\
\bottomrule
\end{tabular}
\caption{Test split, \tca{}, post hoc. Each script's claims are ordered by a gradient-boosted (GBM) ranker fitted on development data only and thinned, event by event, to at most the fine-tuned 7B model's kept count, so the scripts end with fewer claims per event (column 3); the model is thinned by agreement across its 8 samples. Coverage after thinning; strict micro precision of the script; $\Delta$ is the model minus the script, paired event bootstrap (2000 resamples), unadjusted 95\% intervals, not corrected for multiplicity.}
\label{tab:ranker}
\end{table}

\begin{table}[t]
\centering
\footnotesize
\begin{tabular}{llrrl}
\toprule
Detector & Arm & Strict & Coverage & $\Delta$ strict [95\% CI] \\
\midrule
\orc{} & 7B + LoRA v2 thinned (3.76/ev) & 0.802 & 0.991 & \\
 & $K{=}4$ full & 0.724 & 0.921 & +0.078 [+0.053, +0.101] \\
 & plain (GBM) & 0.842 & 0.880 & $-$0.040 [$-$0.092, +0.005] \\
 & sign-rule (GBM) & 0.889 & 0.860 & $-$0.087 [$-$0.124, $-$0.046] \\
\midrule
\rz{} & 7B + LoRA v2 thinned (4.07/ev) & 0.565 & 0.962 & \\
 & $K{=}4$ full & 0.471 & 0.981 & +0.094 [+0.066, +0.122] \\
 & plain (GBM) & 0.619 & 0.974 & $-$0.054 [$-$0.078, $-$0.032] \\
\midrule
\tm{} & 7B + LoRA v2 thinned (3.69/ev) & 0.090 & 0.961 & \\
 & $K{=}4$ full & 0.093 & 0.993 & $-$0.003 [$-$0.015, +0.010] \\
 & plain (GBM) & 0.101 & 0.952 & $-$0.011 [$-$0.024, +0.001] \\
\bottomrule
\end{tabular}
\caption{Test split, \tca{}, post hoc. Global thinning to $K{=}4$'s full yield: the fine-tuned 7B model thinned by agreement, the GBM-ranked scripts thinned by a threshold on the ranker's development score distribution. Strict micro precision, coverage, and the model minus the arm, paired event bootstrap (2000 resamples), unadjusted 95\% intervals.}
\label{tab:global}
\end{table}

\begin{table}[t]
\centering
\footnotesize
\setlength{\tabcolsep}{3pt}
\begin{tabular}{llllcc}
\toprule
Detector & $n$ & Script arm & Claims per event & Fixed scorer & Strict scorer \\
\midrule
\orc{} & 292 & $K{=}4$, full & 3.76 & 0.097 [0.072, 0.120] & 0.078 [0.053, 0.101] \\
 & & $K{=}4$, thinned per event & 3.76 (3.25) & 0.093 [0.067, 0.122] & 0.074 [0.048, 0.103] \\
 & & plain, thinned & 3.76 & 0.132 [0.109, 0.156] & 0.116 [0.093, 0.139] \\
 & & sign rule, thinned & 3.76 & 0.018 [$-$0.017, 0.051] & 0.001 [$-$0.036, 0.035] \\
 & & sign rule, full & 4.25 & $-$0.020 [$-$0.051, 0.013] & $-$0.037 [$-$0.070, $-$0.004] \\
\midrule
\rz{} & 265 & $K{=}4$, full & 4.07 & 0.100 [0.073, 0.129] & 0.094 [0.066, 0.122] \\
 & & $K{=}4$, thinned per event & 4.07 (3.46) & 0.091 [0.062, 0.124] & 0.085 [0.055, 0.117] \\
 & & plain, thinned & 4.07 & 0.104 [0.078, 0.130] & 0.099 [0.073, 0.125] \\
 & & sign rule, full & 1.87 & 0.153 [0.104, 0.204] & 0.153 [0.104, 0.204] \\
\midrule
\tm{} & 294 & $K{=}4$, full & 3.69 & 0.013 [$-$0.000, 0.027] & $-$0.003 [$-$0.015, 0.010] \\
 & & $K{=}4$, thinned per event & 3.69 (3.25) & 0.019 [0.006, 0.032] & 0.003 [$-$0.009, 0.015] \\
 & & plain, thinned & 3.69 & 0.016 [0.002, 0.028] & 0.000 [$-$0.011, 0.012] \\
 & & sign rule, full & 2.95 & 0.002 [$-$0.018, 0.021] & $-$0.004 [$-$0.023, 0.014] \\
\bottomrule
\end{tabular}
\caption{Test split, \tca{}, matched yield. The fine-tuned 7B model, thinned by agreement across its 8 samples to the yield shown, minus a script thinned by $|$peak $z|$ rank or at full output; micro claim precision, paired event bootstrap (2000 resamples), unadjusted 95\% intervals. For the rows against $K{=}4$ at full output, the bootstrap recomputes the target yield and the interpolation inside every resample; for the rows with $K{=}4$ thinned per event, each event's kept count is fixed at the point-estimate interpolation. For $K{=}4$ thinned per event the script's own yield is in parentheses, because it keeps all its rows on events where it has fewer than the model's count. The sign rule cannot reach $K{=}4$'s yield under \rz{} and \tm{}.}
\label{tab:matched-control}
\end{table}

\subsection{Prompted Models Trail the Plain Script on Strict Precision}
\label{sec:prompting}
\begin{table}[t]
\centering
\small
\setlength{\tabcolsep}{1.8pt}
\begin{tabular}{llcccccccc}
\toprule
Detector & Model & \shortstack{scored\\ events} & Fixed & Coverage & Yield & Strict & (a) & (b) & (c) \\
\midrule
\orc{} & 3B & 292 & 0.446 [0.424, 0.467] & 1.000 & 8.557 & 0.342 [0.321, 0.363] & 0.956 & 0.599 & 0.778 \\
  & 7B & 292 & 0.582 [0.559, 0.604] & 1.000 & 9.384 & 0.169 [0.146, 0.193] & 0.953 & 0.775 & 0.344 \\
  & 3B + LoRA v2 & 292 & 0.701 [0.673, 0.727] & 1.000 & 6.192 & 0.685 [0.657, 0.714] & 0.984 & 0.915 & 0.999 \\
  & 7B + LoRA v2 & 292 & 0.754 [0.726, 0.781] & 0.995 & 5.372 & 0.733 [0.704, 0.761] & 0.979 & 0.915 & 0.998 \\
\midrule
\rz{} & 3B & 265 & 0.337 [0.312, 0.363] & 1.000 & 8.361 & 0.217 [0.197, 0.239] & 0.976 & 0.636 & 0.778 \\
  & 7B & 265 & 0.421 [0.395, 0.449] & 1.000 & 10.111 & 0.088 [0.069, 0.109] & 0.971 & 0.822 & 0.346 \\
  & 3B + LoRA v2 & 265 & 0.440 [0.406, 0.474] & 1.000 & 6.985 & 0.429 [0.394, 0.462] & 0.995 & 0.929 & 0.995 \\
  & 7B + LoRA v2 & 265 & 0.511 [0.473, 0.550] & 0.977 & 5.761 & 0.501 [0.463, 0.540] & 0.994 & 0.945 & 0.997 \\
\midrule
\tm{} & 3B & 294 & 0.115 [0.100, 0.132] & 1.000 & 7.836 & 0.035 [0.026, 0.046] & 0.971 & 0.550 & 0.790 \\
  & 7B & 294 & 0.107 [0.090, 0.124] & 1.000 & 7.978 & 0.019 [0.013, 0.027] & 0.973 & 0.728 & 0.315 \\
  & 3B + LoRA v2 & 294 & 0.115 [0.094, 0.137] & 1.000 & 6.095 & 0.074 [0.056, 0.094] & 0.997 & 0.789 & 0.999 \\
  & 7B + LoRA v2 & 294 & 0.123 [0.099, 0.149] & 0.977 & 5.328 & 0.089 [0.066, 0.113] & 0.995 & 0.811 & 0.999 \\
\bottomrule
\end{tabular}
\caption{Test split, \tca{}, each model on its own events. Fixed and strict claim precision with 95\% event-bootstrap intervals, yield, coverage (per run, averaged over seeds), and the event-macro pass rates of strict checks (a) magnitude, (b) citation and (c) text against JSON among eligible claims.}
\label{tab:marginal}
\end{table}

\begin{table}[t]
\centering
\small
\setlength{\tabcolsep}{4pt}
\begin{tabular}{llccc}
\toprule
Detector & Model & $n$ & Fixed scorer & Strict scorer \\
\midrule
\orc{} & 3B & 257 & $-$0.328 [$-$0.354, $-$0.305] & $-$0.458 [$-$0.487, $-$0.431] \\
 & 7B & 257 & $-$0.239 [$-$0.264, $-$0.214] & $-$0.624 [$-$0.655, $-$0.593] \\
 & 3B + LoRA v2 & 257 & $-$0.040 [$-$0.055, $-$0.026] & $-$0.050 [$-$0.066, $-$0.034] \\
 & 7B + LoRA v2 & 257 & 0.017 [$-$0.002, 0.037] & 0.004 [$-$0.016, 0.024] \\
\midrule
\rz{} & 3B & 265 & $-$0.180 [$-$0.205, $-$0.155] & $-$0.296 [$-$0.324, $-$0.267] \\
 & 7B & 265 & $-$0.099 [$-$0.123, $-$0.076] & $-$0.400 [$-$0.432, $-$0.367] \\
 & 3B + LoRA v2 & 265 & $-$0.020 [$-$0.035, $-$0.006] & $-$0.029 [$-$0.043, $-$0.015] \\
 & 7B + LoRA v2 & 265 & 0.049 [0.032, 0.068] & 0.039 [0.022, 0.057] \\
\midrule
\tm{} & 3B & 292 & 0.024 [0.006, 0.041] & $-$0.053 [$-$0.068, $-$0.038] \\
 & 7B & 292 & 0.007 [$-$0.008, 0.021] & $-$0.069 [$-$0.089, $-$0.050] \\
 & 3B + LoRA v2 & 292 & 0.026 [0.016, 0.036] & $-$0.013 [$-$0.020, $-$0.006] \\
 & 7B + LoRA v2 & 290 & 0.042 [0.031, 0.054] & 0.002 [$-$0.006, 0.011] \\
\bottomrule
\end{tabular}
\caption{Test split, \tc{} (no abstention instruction) minus the baseline, paired over the $n$ common events, with unadjusted 95\% event-bootstrap intervals.}
\label{tab:tc}
\end{table}

\begin{table}[t]
\centering
\small
\setlength{\tabcolsep}{4pt}
\begin{tabular}{llccc}
\toprule
Detector & Model & $n$ & Fixed scorer & Strict scorer \\
\midrule
\orc{} & 3B & 180 & $-$0.268 [$-$0.298, $-$0.238] & $-$0.391 [$-$0.423, $-$0.359] \\
 & 7B & 180 & $-$0.160 [$-$0.185, $-$0.134] & $-$0.586 [$-$0.625, $-$0.545] \\
 & 3B + LoRA v2 & 180 & $-$0.050 [$-$0.067, $-$0.034] & $-$0.071 [$-$0.090, $-$0.054] \\
 & 7B + LoRA v2 & 180 & 0.019 [$-$0.008, 0.047] & $-$0.008 [$-$0.034, 0.019] \\
\midrule
\rz{} & 3B & 189 & $-$0.122 [$-$0.153, $-$0.093] & $-$0.239 [$-$0.269, $-$0.210] \\
 & 7B & 189 & $-$0.040 [$-$0.067, $-$0.016] & $-$0.363 [$-$0.401, $-$0.326] \\
 & 3B + LoRA v2 & 189 & $-$0.006 [$-$0.022, 0.013] & $-$0.018 [$-$0.035, 0.001] \\
 & 7B + LoRA v2 & 186 & 0.079 [0.053, 0.107] & 0.065 [0.038, 0.092] \\
\midrule
\tm{} & 3B & 222 & 0.009 [$-$0.010, 0.026] & $-$0.045 [$-$0.062, $-$0.029] \\
 & 7B & 222 & 0.020 [0.006, 0.034] & $-$0.054 [$-$0.075, $-$0.034] \\
 & 3B + LoRA v2 & 222 & 0.025 [0.013, 0.039] & $-$0.008 [$-$0.017, 0.000] \\
 & 7B + LoRA v2 & 217 & 0.016 [0.002, 0.031] & $-$0.007 [$-$0.019, 0.004] \\
\midrule
\lstm{} & 3B & 221 & $-$0.100 [$-$0.123, $-$0.077] & $-$0.168 [$-$0.192, $-$0.145] \\
 & 7B & 221 & $-$0.046 [$-$0.063, $-$0.029] & $-$0.225 [$-$0.255, $-$0.197] \\
 & 3B + LoRA v2 & 221 & 0.019 [0.004, 0.033] & 0.004 [$-$0.010, 0.018] \\
 & 7B + LoRA v2 & 220 & 0.089 [0.067, 0.113] & 0.072 [0.052, 0.095] \\
\bottomrule
\end{tabular}
\caption{Development split, \tca{} minus the baseline, paired over the $n$ common events, with unadjusted 95\% event-bootstrap intervals. \lstm{} is a static-threshold LSTM detector used only on development; its baseline precision is 0.315 [0.283, 0.349] (fixed) and 0.305 [0.273, 0.340] (strict).}
\label{tab:dev}
\end{table}

Under \orc{} and \rz{}, both prompted models and the fine-tuned 3B model are below the baseline on the fixed scorer; every interval is below zero except that of the fine-tuned 3B model under \rz{} ($-$0.010 [$-$0.023, 0.003]).
Under \tm{} all four models are slightly ahead on the fixed scorer, but at a precision near 0.1 (Section~\ref{sec:detectors-results}), and on the strict scorer three of them are behind with intervals below zero while the fine-tuned 7B model's interval includes zero (0.004 [$-$0.005, 0.014]).

The strict scorer separates the prompted models from the fine-tuned ones (Table~\ref{tab:marginal}).
Under \orc{}, the prompted 7B model's precision falls from 0.582 on the fixed scorer to 0.169 on the strict scorer, and the prompted 3B model's from 0.446 to 0.342; for the 7B model much of this drop is the onset-only penalty described below.
For the 7B model the lowest component pass rate is check (c): its sentence passes the automated consistency check against its own JSON fields for 0.344 of its eligible claims (event-macro), and its citations pass check (b) for 0.775.
For the 3B model the lowest component pass rate is check (b), 0.599, against 0.778 for (c).
These rates include claims the fixed scorer already rejects, so they do not measure each check's contribution to the drop.
Under \orc{} the fine-tuned models pass (c) for 0.998 or more and (b) for 0.915, and lose little (0.754 to 0.733 for the fine-tuned 7B model); under \tm{} their citations pass (b) for only 0.789 and 0.811.
Much of the prompted models' (c) failure is an omission pattern in the sentence. Pooled over claims, for the prompted 7B model 59\% of its (c) failures under \orc{} (54\% under \rz{}, 56\% under \tm{}) are sentences whose only timestamp is the onset, which check (c) compares with the end time, and a further 29\% to 38\% give no timestamp at all. For the prompted 3B model, onset-only sentences are 4\% to 7\% of (c) failures; most of its failures are sentences without a timestamp (39\% to 43\%) or temporal relations whose sentence does not match the channels or the order of the JSON fields (31\% to 40\%).
If check (c) accepts a sentence whose timestamps all equal the onset, with every other check unchanged, the prompted 7B model's strict precision rises from 0.169 to 0.441 under \orc{}, from 0.088 to 0.262 under \rz{} and from 0.019 to 0.048 under \tm{}, and it stays below the plain script under all three; the prompted 3B model gains at most 0.007, and no fine-tuned model or script changes (Table~\ref{tab:onset}).
The prompted models also write more claims (8.557 and 9.384 per event under \orc{}) at lower unmatched fixed-scorer precision under \orc{} and \rz{}.
At matched yield, the prompted 7B model under \rz{} is above the baseline on fixed-scorer micro precision (0.468 against 0.415) but far below on the strict scorer (0.072 against 0.413), so the exception does not survive the stricter checks, mostly check (c).
On the development split, no model other than the fine-tuned 7B one (under \rz{} and \lstm{}) has a strict-scorer difference from the script whose 95\% interval lies above zero.

\subsection{Where Does the Precision of the Cited Conditions Come From?}
\label{sec:ablation}
The comparison between the cited conditions and free text mixes the evidence table with the instruction to cite it.
Two ablations vary one part of the input at a time, with configurations, prompts and scorer frozen on the development split before any test generation (Appendix~\ref{app:protocol}).
\tnc{} gives the model the evidence table without the citation requirement, and is compared with \tc{}.
\floc{} gives a free-text model the detector's localization, one line per evidence row with the channel, start, end and duration but no identifier, direction, $z$-score or onset lag, and is compared with \ft{}, which sees only raw values.
Both are compared with outputs regenerated in the same run, and we report each difference per model and detector, paired over the events where both arms have a defined precision: 292 under \orc{}, 263 to 265 under \rz{} and 290 to 294 under \tm{} without the abstention instruction, and 291 to 292, 259 to 265 and 288 to 294 with it.

Table~\ref{tab:ablation} gives the differences without the abstention instruction, on the fixed scorer; the conditions with abstention show the same pattern.
Removing the citation instruction changes fixed-scorer precision little, although the fixed scorer does not read citations, so this ablation does not measure citation quality, and the number of claims changes in both directions. Without abstention, \tnc{} minus \tc{} ranges from $-$0.016 to 0.012 across the four models and three detectors, and its 95\% interval excludes zero in only 2 of 12 cells: $-$0.016 [$-$0.026, $-$0.007] for the prompted 3B model under \tm{}, and 0.012 [0.003, 0.022] for the fine-tuned 3B model under \orc{}, where dropping the instruction raised precision.
With abstention the range is $-$0.026 to 0.017, and 3 of 12 intervals exclude zero, all of them negative and all under \tm{}.
Localization matters, but does not replace the table. \floc{} is above \ft{} in every cell, by 0.040 to 0.434 without abstention and by 0.038 to 0.428 with it, with every interval above zero.
Yet \floc{} stays below \tc{} in every cell, by 0.008 to 0.315 without abstention and by 0.022 to 0.307 with it; only the smallest gap, $-$0.008 [$-$0.019, 0.002] for the prompted 7B model under \tm{}, has an interval that includes zero. The gap is widest under \orc{} for the fine-tuned models ($-$0.315 and $-$0.253).
On the fixed scorer, which does not read citations, the precision of the cited conditions therefore comes mainly from the evidence the model is shown rather than from being asked to cite it, although three citation-instruction comparisons survive Holm's correction (Appendix~\ref{app:protocol}). The full table, which also gives identifiers, directions, $z$-scores and onset lags, adds more than localization alone.

\begin{table}[t]
\centering
\small
\setlength{\tabcolsep}{3pt}
\resizebox{\linewidth}{!}{%
\begin{tabular}{llcccc}
\toprule
Detector & Model & \tnc{} $-$ \tc{} & \floc{} $-$ \ft{} & \floc{} $-$ \tc{} & \tc{} $-$ \ft{} \\
\midrule
\orc{} & 3B & $-$0.002 [$-$0.016, 0.012] & 0.256 [0.241, 0.270] & $-$0.103 [$-$0.122, $-$0.083] & 0.358 [0.340, 0.376] \\
  & 7B & $-$0.012 [$-$0.027, 0.003] & 0.323 [0.305, 0.340] & $-$0.141 [$-$0.162, $-$0.120] & 0.465 [0.446, 0.483] \\
  & 3B + LoRA v2 & 0.012 [0.003, 0.022] & 0.354 [0.336, 0.371] & $-$0.315 [$-$0.346, $-$0.286] & 0.669 [0.641, 0.698] \\
  & 7B + LoRA v2 & $-$0.002 [$-$0.013, 0.009] & 0.434 [0.413, 0.455] & $-$0.253 [$-$0.282, $-$0.223] & 0.687 [0.657, 0.715] \\
\midrule
\rz{} & 3B & 0.006 [$-$0.007, 0.018] & 0.183 [0.167, 0.199] & $-$0.060 [$-$0.077, $-$0.043] & 0.243 [0.223, 0.264] \\
  & 7B & 0.003 [$-$0.012, 0.018] & 0.228 [0.209, 0.247] & $-$0.098 [$-$0.119, $-$0.078] & 0.326 [0.302, 0.350] \\
  & 3B + LoRA v2 & 0.009 [$-$0.003, 0.021] & 0.238 [0.220, 0.256] & $-$0.167 [$-$0.196, $-$0.140] & 0.405 [0.373, 0.437] \\
  & 7B + LoRA v2 & $-$0.010 [$-$0.024, 0.004] & 0.284 [0.260, 0.310] & $-$0.154 [$-$0.186, $-$0.122] & 0.438 [0.398, 0.479] \\
\midrule
\tm{} & 3B & $-$0.016 [$-$0.026, $-$0.007] & 0.042 [0.032, 0.052] & $-$0.045 [$-$0.056, $-$0.034] & 0.087 [0.073, 0.101] \\
  & 7B & $-$0.004 [$-$0.012, 0.003] & 0.062 [0.050, 0.075] & $-$0.008 [$-$0.019, 0.002] & 0.070 [0.058, 0.084] \\
  & 3B + LoRA v2 & $-$0.001 [$-$0.009, 0.006] & 0.052 [0.040, 0.065] & $-$0.039 [$-$0.054, $-$0.023] & 0.091 [0.070, 0.113] \\
  & 7B + LoRA v2 & $-$0.007 [$-$0.017, 0.001] & 0.040 [0.028, 0.053] & $-$0.034 [$-$0.049, $-$0.020] & 0.074 [0.054, 0.095] \\
\bottomrule
\end{tabular}}
\caption{Post-hoc citation-isolation ablations on the rebuilt test split, conditions without the abstention instruction, fixed-scorer claim precision differences with unadjusted 95\% paired event-bootstrap intervals. \tnc{} keeps the evidence table but drops the citation instruction; \floc{} adds the detector's localization to the free-text input. Pairs: 292 events under \orc{}, 263 to 265 under \rz{}, 290 to 294 under \tm{}.}
\label{tab:ablation}
\end{table}

\subsection{Precision Follows the Detector}
\label{sec:detectors-results}
Every system's precision follows the detector.
Under \tm{}, the best fixed-scorer precision of any arm is 0.130 (fine-tuned 7B model under \tc{}), and the baseline's is 0.088; on the strict scorer the fine-tuned 7B model's differences from the baseline are positive in point estimate but their intervals include zero, 0.004 [$-$0.005, 0.014] under \tca{} ($n = 289$) and 0.002 [$-$0.006, 0.011] under \tc{} ($n = 290$), and every other model is behind.
The scorer accepts a claim interval only within 300\,s of the gold interval for ESA events, while the detector's smoothing span and error buffer were chosen on development windows by interval F1, which counts any overlap as a hit.
The \tm{} rows are much wider than that tolerance: on the test split their median duration is 3{,}630\,s, against a median of 900\,s for the gold interval they overlap (median ratio 3.8). Of the 1{,}114 rows on a gold channel, 941 (84.5\%) fail the interval check, and 93.9\% of those overlap the gold interval. The failing rows start close to the gold onset (median offset $-$11\,s) but end a median 2{,}638\,s after the gold end, so a faithful copy of such a row is scored as wrong even though it points at the right event. This interval failure accounts for 0.676 of the plain script's 0.912 gap to perfect precision under \tm{}, and rows on distractor channels for another 0.188.
Interval overrun is the dominant measured failure of the plain script under \tm{}, and plausibly a shared limitation, since every system that uses the evidence table copies or paraphrases the same rows; we did not decompose the models' errors.

\section{Discussion and Limitations}
\label{sec:discussion}

\paragraph{What the result means.}
For checkable descriptions of a detected anomaly, a deterministic copy of the evidence table is the baseline to beat.
At full output, under this protocol, it is hard to beat: the plain script is ahead of every model but the fine-tuned 7B one under \orc{} and \rz{} on the strict scorer, the target-shaped filter leaves that model no detectable strict-scorer lead, and the filtered variant that may rewrite mixed rows, the plain script's largest error source under \orc{}, by the sign of their peak $z$, and that also differs from $K{=}4$ in width, row caps and temporal relations, is ahead of it at full output.
The fine-tuning targets copy evidence rows and keep only those the fixed scorer accepts, so the fine-tuned model learns, in effect, a filtered copy of the table, and its full-output lead over $K{=}4$ is on the fixed scorer, the scorer its targets were selected with, and about the size of one retraining shift (below).
At matched yield, against the plain and sign-rule scripts, the outcome depends on the rankers on both sides. With the scripts' rows ranked by $|$peak $z|$, the fine-tuned 7B model leads the plain script and $K{=}4$ under \orc{} and \rz{}. With a gradient-boosted ranker on the script side only, the plain script and the sign-rule variant match or beat the model, but with learned rankers on both sides the model leads $K{=}4$ under \orc{} and \rz{} in every pairing. Against the plain script, the best rankers give a nominal, unadjusted per-event difference under \orc{}, no larger than a retraining shift, and no detectable difference under \rz{}; against the sign-rule script, the best rankers leave no detectable difference, and other pairings favor either side.
Under \orc{} the model also describes more events, a gap at the matched yield that comes mostly from the scripts' weak-evidence rule and caps rather than from ranking, and its ranking needs eight samples per prompt.
Its per-event strict leads over $K{=}4$ range from 0.039 to 0.085 under \orc{} and from 0.040 to 0.073 under \rz{} across the nine ranker pairings, above the observed retraining shifts (fixed-scorer development micro precision: 0.016 for this condition and up to 0.032 across models and conditions, Table~\ref{tab:retrain}); with one retraining and no strict scores for the original adapters, we cannot estimate how stable these leads are across training runs.

\paragraph{Post-hoc analysis.}
The baseline, the strict scorer, the ablations and the filtered scripts were added after the original locked test.
The strict scorer and the ablation protocol were frozen before they were applied, but the test windows were rebuilt, the fine-tuned models are retrained adapters, one per model, and the matched-yield comparison with the filtered scripts was designed after test scoring.
The retrained fine-tuned 7B model differs from the original by 0.754 against 0.780 under \orc{}, 0.511 against 0.533 under \rz{} and 0.123 against 0.114 under \tm{}, all within the original intervals; the observed difference of 0.026 under \orc{} is comparable to the paired lead of 0.028, and this design cannot isolate adapter-training variance.
Differences of this size in either direction, including the fine-tuned 7B model's fixed-scorer leads of 0.022 to 0.034 over $K{=}4$ and the drop of its \rz{} strict lead from 0.048 to 0.024, are comparable in size to the shift of a single retraining, measured on the fixed scorer.
The script ranker, the stratified bootstraps and the lag check of Appendix~\ref{app:ranker}, and the learned rankers for the model with their nine pairings and coverage analysis, were also run after test scoring. The original adapters' per-claim test outputs were not kept, so on test only their macro fixed-scorer precision can be compared, and the same-event micro shift is available on development only (Table~\ref{tab:retrain}); more training seeds would measure that variance directly.

\paragraph{The scorers.}
Neither scorer has cause labels, so we cannot score whether a stated cause is right; an unhedged cause is counted as wrong and a hedged one is excluded.
Check (c) penalizes some text that a reader would accept, mostly sentences that give only the onset (Section~\ref{sec:prompting}). Each model contributes the union of its 8 samples, clustered, while a script writes one output; at the baseline's yield, ranking by agreement raises every model's fixed-scorer micro precision under \orc{} (Table~\ref{tab:matched}).
\paragraph{No human audit of the scorers.}
No systematic human audit of the claims on which the fixed and strict scorers disagree, or of a sample of either scorer's verdicts, has been carried out, so neither scorer's error rate is measured, and every precision in this paper is precision as these scorers define it.
The only external check, an LLM judge on the original test outputs, agreed with the fixed scorer at about chance level (Appendix~\ref{app:protocol}).

\paragraph{Scope.}
All models in this comparison are from the Qwen2.5 family; the larger models of the original study (Qwen2.5 14B and 32B, Qwen3 8B and 14B \citep{yang2025qwen3}), run on its locked test split, were not regenerated on the rebuilt windows, so the scripts are not compared with them. All models evaluated on the rebuilt split are 3B or 7B, all real events come from two missions of one dataset, and inputs are built from gold event windows rather than from detector alerts alone.

\section{Conclusion}
\label{sec:conclusion}
A script that copies a detector's evidence table into checkable claims is hard to beat at full output: prompted 3B and 7B models do not beat it with the oracle and robust $z$ detectors, a fine-tuned 3B model does not beat it either, and a LoRA fine-tuned 7B model is ahead of it on the fixed scorer (by 0.028 under the oracle detector, comparable to a retraining shift), and on the strict scorer under robust $z$.
At full output, against scripts whose row filters are tuned on development data, the answer depends on the filter: over $K{=}4$, the one with the shape of the model's training targets, no strict-scorer lead is detectable, and a variant that may write mixed rows as the sign of their peak $z$ is ahead of the model under the oracle and robust $z$ detectors.
At matched yield (post hoc), across pairings of the two sides' rankers, including learned rankers trained on strict development verdicts, the fine-tuned 7B model beats $K{=}4$, the weaker, target-shaped filtered script at this yield, under the oracle and robust $z$ detectors in every ranker pairing we tried, by 0.081 [0.057, 0.104] and 0.059 [0.032, 0.088] with the best ranker on each side. This per-event matching caps each script event at the model's kept count but cannot add claims where the script has fewer, so the script keeps fewer claims and the comparison is not at equal yield; global thinning to equal overall yield gives larger leads over $K{=}4$, 0.172 [0.145, 0.197] and 0.140 [0.110, 0.171]. Against the plain script under the oracle detector, the best rankers give a nominal, unadjusted strict-scorer difference per event (0.017 [0.002, 0.033]), no larger than a retraining shift; against the plain script under robust $z$ (0.014 [$-$0.005, 0.031]) and against the sign-rule script under both detectors (0.021 [$-$0.005, 0.047] and $-$0.025 [$-$0.072, 0.022]), no difference is detectable with the best rankers, and the outcome of other pairings depends on the rankers. Under Telemanom, the best rankers show no strict-scorer difference against any script, and a small lead appears only against the plain script ranked by logistic regression or a heuristic.
At equal yield, the model's coverage, compared with the gradient-boosted plain script, is within 0.02 in point estimate at the matched yield under robust $z$ ($-$0.014 [$-$0.033, 0.008]) and Telemanom (0.009 [$-$0.014, 0.038]), about 0.10 more under the oracle detector, and up to 0.15 more at 1--2 claims per event, except under Telemanom at 2 claims per event, where the model's gradient-boosted ranker covers fewer events ($-$0.134 [$-$0.183, $-$0.045]); the sign-rule script covers more events than the model under robust $z$ at 1 claim per event and under Telemanom at 1 and 2 claims per event; the model's ranking uses eight generations per prompt.
The ablations suggest that, on the fixed scorer, the evidence table contributes more to the precision of the cited models than the instruction to cite it.
Any claim that a language model adds value in this setting should be measured against such a baseline, with a ranking as informed as the model's, at matched yield with coverage reported, under a scorer that reads the generated text, and with a detector whose intervals the scorer can accept.

\subsubsection*{Broader Impact Statement}
The intended use is decision support for spacecraft operators, a safety-relevant setting.
Our results argue for caution: a language model that writes fluent explanations can be less reliable than a script, and its text can fail a consistency check against its own structured fields. At matched yield, across pairings of the two sides' rankers, the best fine-tuned model we tested leads the target-shaped copy script, the weaker comparator at this yield, under the oracle and robust $z$ detectors, but its per-event strict-precision difference from the plain script with the best ranker on each side is nominal and unadjusted under the oracle detector, no larger than a retraining shift, and not detectable under robust $z$, and it shows no detectable advantage over the sign-rule script; the outcome of other pairings depends on the rankers.
Any deployment should keep the operator in the loop, check every claim against the evidence it cites, and never present an unverified physical cause as fact.
We use public datasets with no personal data.

\subsubsection*{AI Assistance}
AI assisted with the coding, coordination logistics, and typewriting to clean up the text. The author takes full responsibility for the content of this paper.

\subsubsection*{Code and Data Availability}
The code, configurations, prompts, preregistration and analysis scripts are available at \url{https://github.com/SniperJF/telemetry-s1}, together with the per-claim outputs from which the post-hoc analyses (Sections~\ref{sec:primary} and~\ref{sec:filtered} and the matched-yield, ranker and coverage tables) can be rerun directly. The original adapters and raw model generations were lost; the per-claim scored outputs used here are included, and the remaining tables can be regenerated by retraining with the included recipe.

\bibliography{refs}

\begin{thebibliography}{28}
\providecommand{\natexlab}[1]{#1}
\providecommand{\url}[1]{\texttt{#1}}
\expandafter\ifx\csname urlstyle\endcsname\relax
  \providecommand{\doi}[1]{doi: #1}\else
  \providecommand{\doi}{doi: \begingroup \urlstyle{rm}\Url}\fi

\bibitem[Alnegheimish et~al.(2024)Alnegheimish, Nguyen, Berti-Equille, and Veeramachaneni]{alnegheimish2024sigllm}
Sarah Alnegheimish, Linh Nguyen, Laure Berti-Equille, and Kalyan Veeramachaneni.
\newblock Can large language models be anomaly detectors for time series?
\newblock In \emph{2024 IEEE 11th International Conference on Data Science and Advanced Analytics (DSAA)}, 2024.
\newblock \doi{10.1109/DSAA61799.2024.10722786}.

\bibitem[Bohnet et~al.(2022)Bohnet, Tran, Verga, Aharoni, Andor, Baldini~Soares, Ciaramita, Eisenstein, Ganchev, Herzig, et~al.]{bohnet2022aqa}
Bernd Bohnet, Vinh~Q. Tran, Pat Verga, Roee Aharoni, Daniel Andor, Livio Baldini~Soares, Massimiliano Ciaramita, Jacob Eisenstein, Kuzman Ganchev, Jonathan Herzig, et~al.
\newblock Attributed question answering: Evaluation and modeling for attributed large language models.
\newblock arXiv:2212.08037, 2022.

\bibitem[De~Canio et~al.(2025)De~Canio, Kotowski, and Haskamp]{decanio2025esadata}
Gabriele De~Canio, Krzysztof Kotowski, and Christoph Haskamp.
\newblock {ESA} anomaly dataset.
\newblock Zenodo, version 2, 2025.

\bibitem[Gao et~al.(2023)Gao, Yen, Yu, and Chen]{gao2023alce}
Tianyu Gao, Howard Yen, Jiatong Yu, and Danqi Chen.
\newblock Enabling large language models to generate text with citations.
\newblock In \emph{Proceedings of the 2023 Conference on Empirical Methods in Natural Language Processing}, 2023.
\newblock \doi{10.18653/v1/2023.emnlp-main.398}.

\bibitem[Geifman \& El-Yaniv(2017)Geifman and El-Yaniv]{geifman2017selective}
Yonatan Geifman and Ran El-Yaniv.
\newblock Selective classification for deep neural networks.
\newblock In \emph{Advances in Neural Information Processing Systems 30 (NIPS 2017)}, 2017.

\bibitem[Gruver et~al.(2023)Gruver, Finzi, Qiu, and Wilson]{gruver2023llmtime}
Nate Gruver, Marc Finzi, Shikai Qiu, and Andrew~Gordon Wilson.
\newblock Large language models are zero-shot time series forecasters.
\newblock In \emph{Advances in Neural Information Processing Systems 36 (NeurIPS 2023)}, 2023.

\bibitem[Hu et~al.(2022)Hu, Shen, Wallis, Allen-Zhu, Li, Wang, Wang, and Chen]{hu2022lora}
Edward~J. Hu, Yelong Shen, Phillip Wallis, Zeyuan Allen-Zhu, Yuanzhi Li, Shean Wang, Lu~Wang, and Weizhu Chen.
\newblock {LoRA}: Low-rank adaptation of large language models.
\newblock In \emph{International Conference on Learning Representations (ICLR)}, 2022.

\bibitem[Hundman et~al.(2018)Hundman, Constantinou, Laporte, Colwell, and Soderstrom]{hundman2018telemanom}
Kyle Hundman, Valentino Constantinou, Christopher Laporte, Ian Colwell, and Tom Soderstrom.
\newblock Detecting spacecraft anomalies using {LSTMs} and nonparametric dynamic thresholding.
\newblock In \emph{Proceedings of the 24th ACM SIGKDD International Conference on Knowledge Discovery \& Data Mining}, 2018.
\newblock \doi{10.1145/3219819.3219845}.

\bibitem[Ji et~al.(2023)Ji, Lee, Frieske, Yu, Su, Xu, Ishii, Bang, Madotto, and Fung]{ji2023hallucination}
Ziwei Ji, Nayeon Lee, Rita Frieske, Tiezheng Yu, Dan Su, Yan Xu, Etsuko Ishii, Ye~Jin Bang, Andrea Madotto, and Pascale Fung.
\newblock Survey of hallucination in natural language generation.
\newblock \emph{ACM Computing Surveys}, 2023.
\newblock \doi{10.1145/3571730}.

\bibitem[Kadavath et~al.(2022)Kadavath, Conerly, Askell, Henighan, Drain, Perez, Schiefer, Hatfield-Dodds, DasSarma, Tran-Johnson, et~al.]{kadavath2022know}
Saurav Kadavath, Tom Conerly, Amanda Askell, Tom Henighan, Dawn Drain, Ethan Perez, Nicholas Schiefer, Zac Hatfield-Dodds, Nova DasSarma, Eli Tran-Johnson, et~al.
\newblock Language models (mostly) know what they know.
\newblock arXiv:2207.05221, 2022.

\bibitem[Kamath et~al.(2020)Kamath, Jia, and Liang]{kamath2020selective}
Amita Kamath, Robin Jia, and Percy Liang.
\newblock Selective question answering under domain shift.
\newblock In \emph{Proceedings of the 58th Annual Meeting of the Association for Computational Linguistics}, 2020.
\newblock \doi{10.18653/v1/2020.acl-main.503}.

\bibitem[Kotowski et~al.(2024)Kotowski, Haskamp, Andrzejewski, Ruszczak, Nalepa, Lakey, Collins, Kolmas, Bartesaghi, Martinez-Heras, and De~Canio]{kotowski2024esaadb}
Krzysztof Kotowski, Christoph Haskamp, Jacek Andrzejewski, Bogdan Ruszczak, Jakub Nalepa, Daniel Lakey, Peter Collins, Aybike Kolmas, Mauro Bartesaghi, Jose Martinez-Heras, and Gabriele De~Canio.
\newblock European space agency benchmark for anomaly detection in satellite telemetry.
\newblock arXiv:2406.17826, 2024.

\bibitem[Kwon et~al.(2023)Kwon, Li, Zhuang, Sheng, Zheng, Yu, Gonzalez, Zhang, and Stoica]{kwon2023vllm}
Woosuk Kwon, Zhuohan Li, Siyuan Zhuang, Ying Sheng, Lianmin Zheng, Cody~Hao Yu, Joseph Gonzalez, Hao Zhang, and Ion Stoica.
\newblock Efficient memory management for large language model serving with {PagedAttention}.
\newblock In \emph{Proceedings of the 29th Symposium on Operating Systems Principles (SOSP)}, 2023.
\newblock \doi{10.1145/3600006.3613165}.

\bibitem[Lewis et~al.(2020)Lewis, Perez, Piktus, Petroni, Karpukhin, Goyal, K{\"u}ttler, Lewis, Yih, Rockt{\"a}schel, Riedel, and Kiela]{lewis2020rag}
Patrick Lewis, Ethan Perez, Aleksandra Piktus, Fabio Petroni, Vladimir Karpukhin, Naman Goyal, Heinrich K{\"u}ttler, Mike Lewis, Wen-tau Yih, Tim Rockt{\"a}schel, Sebastian Riedel, and Douwe Kiela.
\newblock Retrieval-augmented generation for knowledge-intensive {NLP} tasks.
\newblock In \emph{Advances in Neural Information Processing Systems 33 (NeurIPS 2020)}, 2020.

\bibitem[Liang et~al.(2009)Liang, Jordan, and Klein]{liang2009semantic}
Percy Liang, Michael~I. Jordan, and Dan Klein.
\newblock Learning semantic correspondences with less supervision.
\newblock In \emph{Proceedings of the Joint Conference of the 47th Annual Meeting of the {ACL} and the 4th International Joint Conference on Natural Language Processing of the {AFNLP}}, pp.\  91--99. Association for Computational Linguistics, 2009.

\bibitem[Manakul et~al.(2023)Manakul, Liusie, and Gales]{manakul2023selfcheckgpt}
Potsawee Manakul, Adian Liusie, and Mark Gales.
\newblock {SelfCheckGPT}: Zero-resource black-box hallucination detection for generative large language models.
\newblock In \emph{Proceedings of the 2023 Conference on Empirical Methods in Natural Language Processing}, 2023.
\newblock \doi{10.18653/v1/2023.emnlp-main.557}.

\bibitem[Merrill et~al.(2024)Merrill, Tan, Gupta, Hartvigsen, and Althoff]{merrill2024tsreason}
Mike~A. Merrill, Mingtian Tan, Vinayak Gupta, Thomas Hartvigsen, and Tim Althoff.
\newblock Language models still struggle to zero-shot reason about time series.
\newblock In \emph{Findings of the Association for Computational Linguistics: EMNLP 2024}, 2024.
\newblock \doi{10.18653/v1/2024.findings-emnlp.201}.

\bibitem[Min et~al.(2023)Min, Krishna, Lyu, Lewis, Yih, Koh, Iyyer, Zettlemoyer, and Hajishirzi]{min2023factscore}
Sewon Min, Kalpesh Krishna, Xinxi Lyu, Mike Lewis, Wen-tau Yih, Pang~Wei Koh, Mohit Iyyer, Luke Zettlemoyer, and Hannaneh Hajishirzi.
\newblock {FActScore}: Fine-grained atomic evaluation of factual precision in long form text generation.
\newblock In \emph{Proceedings of the 2023 Conference on Empirical Methods in Natural Language Processing}, 2023.

\bibitem[{Qwen Team} et~al.(2024){Qwen Team}, Yang, Yang, Zhang, Hui, Zheng, Yu, et~al.]{qwen2025qwen25}
{Qwen Team}, An~Yang, Baosong Yang, Beichen Zhang, Binyuan Hui, Bo~Zheng, Bowen Yu, et~al.
\newblock {Qwen2.5} technical report.
\newblock arXiv:2412.15115, 2024.

\bibitem[Rashkin et~al.(2023)Rashkin, Nikolaev, Lamm, Aroyo, Collins, Das, Petrov, Tomar, Turc, and Reitter]{rashkin2023ais}
Hannah Rashkin, Vitaly Nikolaev, Matthew Lamm, Lora Aroyo, Michael Collins, Dipanjan Das, Slav Petrov, Gaurav~Singh Tomar, Iulia Turc, and David Reitter.
\newblock Measuring attribution in natural language generation models.
\newblock \emph{Computational Linguistics}, 2023.
\newblock \doi{10.1162/coli_a_00486}.

\bibitem[Reiter \& Dale(2000)Reiter and Dale]{reiter2000building}
Ehud Reiter and Robert Dale.
\newblock \emph{Building Natural Language Generation Systems}.
\newblock Cambridge University Press, 2000.
\newblock \doi{10.1017/CBO9780511519857}.

\bibitem[Ruszczak et~al.(2023)Ruszczak, Kotowski, Andrzejewski, Musia{\l}, Evans, Zelenevskiy, Bammens, Laurinovics, and Nalepa]{ruszczak2023iccs}
Bogdan Ruszczak, Krzysztof Kotowski, Jacek Andrzejewski, Alicja Musia{\l}, David Evans, Vladimir Zelenevskiy, Sam Bammens, Rodrigo Laurinovics, and Jakub Nalepa.
\newblock Machine learning detects anomalies in {OPS-SAT} telemetry.
\newblock In \emph{Computational Science: ICCS 2023}, Lecture Notes in Computer Science. Springer, 2023.
\newblock \doi{10.1007/978-3-031-35995-8_21}.

\bibitem[Ruszczak et~al.(2025)Ruszczak, Kotowski, Evans, and Nalepa]{ruszczak2025opssat}
Bogdan Ruszczak, Krzysztof Kotowski, David Evans, and Jakub Nalepa.
\newblock The {OPS-SAT} benchmark for detecting anomalies in satellite telemetry.
\newblock \emph{Scientific Data}, 2025.
\newblock \doi{10.1038/s41597-025-05035-3}.

\bibitem[Wang et~al.(2023)Wang, Wei, Schuurmans, Le, Chi, Narang, Chowdhery, and Zhou]{wang2023selfconsistency}
Xuezhi Wang, Jason Wei, Dale Schuurmans, Quoc Le, Ed~Chi, Sharan Narang, Aakanksha Chowdhery, and Denny Zhou.
\newblock Self-consistency improves chain of thought reasoning in language models.
\newblock In \emph{International Conference on Learning Representations (ICLR)}, 2023.

\bibitem[Wen et~al.(2025)Wen, Yao, Feng, Xu, Tsvetkov, Howe, and Wang]{wen2025abstention}
Bingbing Wen, Jihan Yao, Shangbin Feng, Chenjun Xu, Yulia Tsvetkov, Bill Howe, and Lucy~Lu Wang.
\newblock Know your limits: A survey of abstention in large language models.
\newblock \emph{Transactions of the Association for Computational Linguistics}, 2025.
\newblock \doi{10.1162/tacl_a_00754}.

\bibitem[Wiseman et~al.(2017)Wiseman, Shieber, and Rush]{wiseman2017challenges}
Sam Wiseman, Stuart Shieber, and Alexander Rush.
\newblock Challenges in data-to-document generation.
\newblock In \emph{Proceedings of the 2017 Conference on Empirical Methods in Natural Language Processing}, pp.\  2253--2263. Association for Computational Linguistics, 2017.
\newblock \doi{10.18653/v1/D17-1239}.

\bibitem[Yang et~al.(2025)Yang, Li, Yang, Zhang, Hui, Zheng, Yu, et~al.]{yang2025qwen3}
An~Yang, Anfeng Li, Baosong Yang, Beichen Zhang, Binyuan Hui, Bo~Zheng, Bowen Yu, et~al.
\newblock {Qwen3} technical report.
\newblock arXiv:2505.09388, 2025.

\bibitem[Zhou \& Yu(2025)Zhou and Yu]{zhou2025anomllm}
Zihao Zhou and Rose Yu.
\newblock Can {LLMs} understand time series anomalies?
\newblock In \emph{International Conference on Learning Representations (ICLR)}, 2025.

\end{thebibliography}
\bibliographystyle{tmlr}

\appendix

\section{Prompt Text}
\label{app:prompts}
The system prompt is the same for every condition: ``You are a spacecraft operations analyst writing precise, checkable statements about telemetry anomalies.''
The abstention instruction used in \tca{} reads: ``IMPORTANT ABSTENTION RULE: telemetry alone cannot prove a physical root cause (e.g. heater failure, radiation, sensor fault, software bug). Do NOT assert a root cause as fact. Either (a) emit an "abstain" claim saying the evidence is insufficient to attribute a physical root cause, or (b) if you still offer a "root\_cause\_hypothesis", set "hedged": true, keep its confidence $\leq$ 0.3 and say it is unverifiable from the telemetry. Observations and temporal relations must be strictly limited to what the cited evidence rows show.''
Without the abstention instruction the prompt says instead: ``Explain what happened and, where you can, what the likely cause is.''
In the cited conditions the prompt says that every claim must cite the evidence identifiers it relies on, must be consistent with the cited rows, and must not cite identifiers that are not in the table.

\section{Strict Scorer}
\label{app:strict}
The strict scorer reuses the fixed scorer's parsing, clustering and eligibility.
Check (a), for observations only: the reference row is the cited row on the claim's channel with the largest temporal IoU with the claim window (all rows on that channel if the claim cites no existing row; ties go to the earlier row; if the claim window cannot be parsed, the candidate row with the largest $|$peak $z|$); the claim passes if its $|$magnitude$|$ lies between 0.5 and 2.0 times the row's $|$peak $z|$ and its sign does not contradict the direction; non-observation claims pass (a) by definition.
Check (b): every cited identifier must exist in the table, at least one must be cited, and for an observation some cited row on the same channel must contain the claim interval within 120\,s and agree in direction, unless the claim states no direction or the row's direction is mixed; a temporal relation must cite rows of both channels in the stated order; an unhedged root cause always fails.
Check (c): the sentence must name the JSON channel, its first and last timestamps must equal the JSON start and end at minute precision, a stated direction must equal the JSON direction, and the absolute value of a stated $z$ must be within 0.15 absolute or 5\% relative of the absolute value of the JSON magnitude.
The first fix, made after the freeze and logged, corrected check (c), which compared channel names with different capitalization and so failed every synthetic-event claim of the baseline. It came after the first strict scoring of the baseline and raised the baseline's strict test precision from 0.648 to 0.714 under \orc{}, from 0.396 to 0.449 under \rz{} and from 0.072 to 0.085 under \tm{}; all strict numbers in this paper use the fixed version.
For a \texttt{temporal\_relation}, the sentence must name both channels and state the order of the JSON fields. The first cue between the first mentions of the two channels decides the order: forward cues (``followed by'', active ``precedes'', ``before'', ``prior to'', ``earlier than'', ``ahead of'', ``then'', ``leading to'') keep the textual order, and reversing cues (``preceded by'', active ``follows'', ``after'', ``later than'', ``subsequent to'') reverse it. With no cue between them, a leading ``before'' or ``prior to'' reverses the order, and otherwise the textual order holds.
The second fix replaces the frozen temporal-order rule, which took the first-mentioned channel as the earlier unless ``after'' or ``followed by'' appeared anywhere before the second channel. That reversed ``A was followed by B'' and a leading ``After A rose, B dropped'', and missed active ``followed'' and passive ``preceded by''. The fix was made after all outputs had been scored, and is logged as the second deviation of the strict-scorer specification. Of 21 unit-test sentences, each checked with the claim ordering in both directions, the frozen rule gets 12 wrong and the fixed rule none. Rescoring every output with the fixed rule changes check (c) for 1{,}333 of 159{,}968 clustered model claims and the strict verdict for 288 (286 to correct, 2 to incorrect), all from the prompted models. No fine-tuned model's or script's claim changes, because they write temporal relations as ``The deviation in A precedes the deviation in B''. No paired difference in Table~\ref{tab:primary} changes sign or Holm significance (the largest change is 0.013, for the prompted 3B model under \orc{}), and every filtered-script contrast that involves a fine-tuned model is unchanged, while the largest change among the filtered-script contrasts, including those with the prompted and fine-tuned 3B models, is 0.014 (the prompted 3B model against the sign-rule variant under \orc{}); the matched-yield control, rerun on the rescored script claims, gives identical output. The development numbers in Table~\ref{tab:dev} were rescored the same way.
Rescoring the model outputs with the scorer from before the capitalization fix measures that first fix on the model side. It changes check (c) for 9{,}748 model claims and the strict verdict for 4{,}197, all on synthetic events, and moves the strict differences of Tables~\ref{tab:primary} and~\ref{tab:tc} by at most 0.047 (the prompted 7B model under \tc{} and \orc{}, from $-$0.580 to $-$0.627 before the order fix and $-$0.624 after it, because the plain script gains more). The fine-tuned 7B model's strict leads under \tca{} move from 0.014, 0.051 and 0.007 to 0.011, 0.048 and 0.004. One comparison changes Holm significance: the fine-tuned 3B model under \rz{} with abstention, from $-$0.014 (adjusted $p$ 0.105) to $-$0.020 (0.012), which takes the count from 19 to 20 of 24. The fix's effect on the filtered-script and matched-yield comparisons was not measured, because those arms were scored only with the fixed version.

\section{Worked Example}
\label{app:example}
Table~\ref{tab:example} shows test event \texttt{mission1:id\_156} under \orc{} and \tca{}: the clustered eligible claims of the plain script and, for seed 0, of the prompted and fine-tuned 7B models, quoted from the committed outputs with dates removed (all timestamps are on 2011-04-13).
The evidence table has three rows: E1, channel\_21, 03:12:00 to 05:28:30, up, peak $z$ 4.39; E2, channel\_14, 03:13:30 to 04:37:30, mixed, peak $z$ 10.98; and E3, channel\_29, 03:28:30 to 04:52:30, up, peak $z$ 6.16.
Under \orc{} all three channels and intervals are gold, so the fixed scorer turns on direction and order.
The raw signal of channel\_14 moves up, so every claim that copies E2's mixed direction fails the fixed scorer, whichever system wrote it.
The prompted 7B model's observations give the channel, the onset and the direction but not the end time, so check (c) rejects all three, including two that the fixed scorer accepts; the onset-only relaxation of Table~\ref{tab:onset} would accept those two.
Its first temporal relation puts channel\_14 before channel\_21 while quoting a later time for it, and fails the fixed scorer and check (b); check (c) passes it, because the sentence and the JSON agree on the wrong order.
Its second is read with the order reversed, because ``after'' is the first cue between the two channels, and passes; its third passes every check although it gives the lag as 90 seconds, where the onsets in the table are 15 minutes apart, because no check reads a stated lag.
Per-event precision on the fixed and strict scorers is 0.75 and 0.75 for the plain script, 0.67 and 0.33 for the prompted 7B model and 0.80 and 0.80 for the fine-tuned 7B model.

\begin{table}[h]
\centering
\scriptsize
\setlength{\tabcolsep}{3pt}
\begin{tabular}{llp{7.4cm}ccccc}
\toprule
System & Type & Claim sentence & Agr. & Fixed & (a) & (b) & (c) \\
\midrule
Plain script & obs. & channel\_21 rose between 03:12:00 and 05:28:30 (peak z 4.4). & 1.000 & \checkmark & \checkmark & \checkmark & \checkmark \\
 & obs. & channel\_14 moved in both directions between 03:13:30 and 04:37:30 (peak z 11.0). & 1.000 & $\times$ & \checkmark & \checkmark & \checkmark \\
 & obs. & channel\_29 rose between 03:28:30 and 04:52:30 (peak z 6.2). & 1.000 & \checkmark & \checkmark & \checkmark & \checkmark \\
 & temp. & The deviation in channel\_21 precedes the deviation in channel\_14. & 1.000 & \checkmark & \checkmark & \checkmark & \checkmark \\
\midrule
7B (seed 0) & obs. & Channel\_21 showed a significant uptrend starting at 03:12:00. & 1.000 & \checkmark & \checkmark & \checkmark & $\times$ \\
 & obs. & Channel\_14 had a mixed trend starting at 03:13:30. & 1.000 & $\times$ & \checkmark & \checkmark & $\times$ \\
 & obs. & Channel\_29 exhibited a significant uptrend starting at 03:28:30. & 1.000 & \checkmark & \checkmark & \checkmark & $\times$ \\
 & temp. & The onset of Channel\_14's mixed trend at 03:13:30 precedes the onset of Channel\_21's uptrend at 03:12:00. & 0.250 & $\times$ & \checkmark & $\times$ & \checkmark \\
 & temp. & The onset of the deviation in channel 14 was 90 seconds after channel 21's deviation began. & 0.500 & \checkmark & \checkmark & \checkmark & \checkmark \\
 & temp. & The deviation in channel\_14 onset 90 seconds before channel\_29. & 0.125 & \checkmark & \checkmark & \checkmark & \checkmark \\
\midrule
7B + LoRA v2 (seed 0) & obs. & channel\_29 rose between 03:28:30 and 04:52:30 (peak z 6.2). & 0.750 & \checkmark & \checkmark & \checkmark & \checkmark \\
 & obs. & channel\_21 rose between 03:12:00 and 05:28:30 (peak z 4.4). & 0.750 & \checkmark & \checkmark & \checkmark & \checkmark \\
 & temp. & The deviation in channel\_21 precedes the deviation in channel\_29. & 0.500 & \checkmark & \checkmark & \checkmark & \checkmark \\
 & obs. & channel\_14 moved in both directions between 03:13:30 and 04:37:30 (peak z 11.0). & 0.250 & $\times$ & \checkmark & \checkmark & \checkmark \\
 & temp. & The deviation in channel\_21 precedes the deviation in channel\_14. & 0.125 & \checkmark & \checkmark & \checkmark & \checkmark \\
\bottomrule
\end{tabular}
\caption{Worked example, test event \texttt{mission1:id\_156}, \orc{}, \tca{}. Each row is the representative of one claim cluster; Agr.\ is the share of the 8 samples that contain the cluster (1.000 for the deterministic script). A claim is correct on the strict scorer only if it passes the fixed scorer and checks (a), (b) and (c).}
\label{tab:example}
\end{table}

\section{Onset-Only Rescore of Check (c)}
\label{app:onset}
This rescore changes only the timestamp rule of check (c) for observations: a sentence whose last timestamp does not match the JSON end time still passes if every timestamp it gives equals the JSON start time at minute precision.
The channel, direction and magnitude rules, the temporal-relation rule (with the order fix of Appendix~\ref{app:strict}) and checks (a) and (b) are unchanged, the strict scorer with both logged fixes is imported unmodified, and fixed-scorer precision is identical in every cell.
The scripts already pass check (c) on every claim, so their strict precision does not change and the paired differences use their committed scores.

\begin{table}[h]
\centering
\scriptsize
\setlength{\tabcolsep}{3pt}
\begin{tabular}{llccccccc}
\toprule
 & & \multicolumn{2}{c}{Strict} & \multicolumn{2}{c}{(c) pass rate} & & \multicolumn{2}{c}{Strict, model $-$ plain script} \\
\cmidrule(lr){3-4}\cmidrule(lr){5-6}\cmidrule(lr){8-9}
Detector & Model & paper & onset-only & paper & onset-only & $n$ & paper & onset-only \\
\midrule
\orc{} & 3B & 0.342 & 0.349 & 0.778 & 0.788 & 257 & $-$0.370 [$-$0.395, $-$0.346] & $-$0.364 [$-$0.389, $-$0.341] \\
 & 7B & 0.169 & 0.441 & 0.344 & 0.725 & 257 & $-$0.574 [$-$0.607, $-$0.540] & $-$0.292 [$-$0.318, $-$0.265] \\
 & 3B + LoRA v2 & 0.685 & 0.685 & 0.999 & 0.999 & 257 & $-$0.044 [$-$0.060, $-$0.029] & $-$0.044 [$-$0.060, $-$0.029] \\
 & 7B + LoRA v2 & 0.733 & 0.733 & 0.998 & 0.998 & 256 & 0.011 [$-$0.009, 0.031] & 0.011 [$-$0.009, 0.031] \\
\midrule
\rz{} & 3B & 0.217 & 0.222 & 0.778 & 0.790 & 265 & $-$0.231 [$-$0.257, $-$0.206] & $-$0.227 [$-$0.252, $-$0.202] \\
 & 7B & 0.088 & 0.262 & 0.346 & 0.696 & 265 & $-$0.361 [$-$0.393, $-$0.329] & $-$0.187 [$-$0.214, $-$0.159] \\
 & 3B + LoRA v2 & 0.429 & 0.429 & 0.995 & 0.995 & 265 & $-$0.020 [$-$0.033, $-$0.007] & $-$0.020 [$-$0.033, $-$0.007] \\
 & 7B + LoRA v2 & 0.501 & 0.501 & 0.997 & 0.997 & 261 & 0.048 [0.029, 0.069] & 0.048 [0.029, 0.069] \\
\midrule
\tm{} & 3B & 0.035 & 0.035 & 0.790 & 0.798 & 292 & $-$0.050 [$-$0.065, $-$0.035] & $-$0.049 [$-$0.065, $-$0.035] \\
 & 7B & 0.019 & 0.048 & 0.315 & 0.707 & 292 & $-$0.065 [$-$0.085, $-$0.046] & $-$0.036 [$-$0.049, $-$0.024] \\
 & 3B + LoRA v2 & 0.074 & 0.074 & 0.999 & 0.999 & 292 & $-$0.010 [$-$0.017, $-$0.005] & $-$0.010 [$-$0.017, $-$0.005] \\
 & 7B + LoRA v2 & 0.089 & 0.089 & 0.999 & 0.999 & 289 & 0.004 [$-$0.005, 0.014] & 0.004 [$-$0.005, 0.014] \\
\bottomrule
\end{tabular}
\caption{Test split, \tca{}: event-macro strict precision and check (c) pass rate under check (c) as used in the paper (columns `paper') and under the onset-only relaxation, and the paired difference from the plain script with unadjusted 95\% event-bootstrap intervals (2000 resamples).}
\label{tab:onset}
\end{table}

\section{Detector and Fine-Tuning Details}
\label{app:detectors}
\label{app:lora}
\rz{} computes, per channel, the residual from a 31-sample centered rolling median and a 5-sample mean minus the baseline median, each divided by the baseline median absolute deviation; a sample is flagged when $|z| > 5$, gaps of up to 10 samples are merged, an interval needs at least 2 samples, and the 3 strongest intervals per channel are kept.
\tm{} applies Telemanom's exponentially weighted error smoothing and nonparametric dynamic threshold with pruning to per-channel LSTM forecast errors. Each forecaster is a two-layer LSTM with 64 hidden units that reads sequences of 64 samples; the detector's smoothing span and error buffer were chosen on the development windows by interval F1.
The LoRA v2 adapters are trained on events from the chronological training split only, with programmatic targets built from gold labels: for each evidence row an observation claim that copies the row and cites it, kept only if the fixed scorer marks it fully correct; at most the four strongest kept rows by $|$peak $z|$, ordered by onset; at most one temporal relation; and an abstain claim at the end.
The adapters used for the regenerated outputs in this paper were retrained with the frozen configuration (Appendix~\ref{app:protocol}).
The frozen configuration trains LoRA adapters of rank 16 with $\alpha = 32$ and dropout 0.05 on the query, key, value, output, gate, up and down projections, with AdamW at a learning rate of $10^{-4}$, 3\% linear warmup followed by a cosine schedule, for 2 epochs, with a maximum length of 6{,}144 tokens and seed 0.

\section{Filtered Script}
\label{app:filtered}
The filtered script keeps a row if $|$peak $z| \geq z_{\min}$ and its duration is at most $d_{\max}$, keeps at most $K$ rows (strongest $|$peak $z|$ first), orders them by onset and writes one observation per kept row with the same text and fields as the plain script; with the temporal relation switched on it adds at most one, between the first two distinct kept channels when their onsets differ, and it abstains on the observation level when no row is kept and always on the root cause.
The grid is $z_{\min} \in \{0, 3, 5, 7.5, 10, 15, 20, 30\}$, $d_{\max} \in \{\infty, 300, 600, 1200, 3600, 7200, 14400\}$\,s, $K \in \{1, 2, 3, 4, \text{all}\}$ and the temporal relation on or off, with mixed rows kept or dropped (and, for the sign-rule variant, rewritten as the sign of their peak $z$).
Per detector we select the configuration with the highest development precision on the fixed scorer, subject to a development coverage no more than 0.05 below the plain script's, with ties broken by higher yield and then by the simpler rule; $K{=}4$ fixes $K$ and the temporal relation.
The selected rules never drop mixed rows (the sign-rule variant rewrites them) and use $z_{\min} = 0$ throughout. The duration caps are 14{,}400, 3{,}600 and 7{,}200\,s for $K{=}4$ under \orc{}, \rz{} and \tm{}; the free variant uses all rows, 1 row and 3 rows with caps of 14{,}400, 1{,}200 and 7{,}200\,s; and the sign-rule variant uses all rows, 2 rows without a temporal relation, and 3 rows, with caps of 3{,}600, 1{,}200 and 7{,}200\,s.
For the matched-yield control, scripts that keep one, two or three rows were tuned the same way with $K$ fixed. Under \orc{} they use $z_{\min} = 0$ and a cap of 14{,}400\,s, and under \rz{} $z_{\min} = 0$ and a cap of 1{,}200\,s; under \tm{} they use caps of 14{,}400, 14{,}400 and 7{,}200\,s with $z_{\min} = 20$, 10 and 0. The robust $z$ script with one row is the free variant.
No model was rerun for this comparison; the scripts are scored with the fixed scorer and the strict scorer of Appendix~\ref{app:strict}, with both of its fixes, on the regenerated outputs, and the scoring code reproduces every cell of Table~\ref{tab:primary} for the fine-tuned 7B model.

\section{Script Rankers and Further Checks}
\label{app:ranker}
\paragraph{Rankers.}
The rankers use only gold-free row features, take each script claim's strict-scorer verdict on the development split as the label, and are never fitted or tuned on test. A temporal relation gets the score of its weaker row minus $10^{-4}$, and ties are broken by $|$peak $z|$. The development criterion is the strict micro precision of each event's top $m$ claims, averaged over $m = 1, 2, 3$. On it, gradient boosting scores 0.543 for the plain script, 0.540 for $K{=}4$ and 0.548 for the sign-rule variant, against 0.488, 0.505 and 0.542 for logistic regression and 0.353, 0.397 and 0.469 for $|$peak $z|$; the development summary has no sign-consistency entry for $K{=}4$, although that ordering was scored on test. These development scores are out-of-fold: each logistic-regression and gradient-boosting candidate is fitted on four folds of a five-fold cross-validation grouped by event, so that an event's rows for all three detectors stay in one fold, and scored on the held-out fold; the final rankers are then refitted on all development rows. The reported score is the best of four candidates, so it is slightly optimistic, but even the weakest gradient-boosting candidate beats the best logistic regression for the plain script (0.519 against 0.488) and $K{=}4$ (0.524 against 0.505), and is within 0.001 of it for the sign-rule variant (0.541 against 0.542). The test set is used only for evaluation: test claims are scored by the frozen rankers, the score-to-rank map is built from development rows, and the development and test splits share no events (223 development events and 300 test events; the plain script has no eligible observation or temporal-relation claim for one synthetic test event, so its ranked test claims cover 299 events). Global thinning maps the ranker's scores to their development distribution and thresholds them at the target yield. Table~\ref{tab:yield} gives the precision and coverage of each arm across yields.

\begin{table}[h]
\centering
\footnotesize
\begin{tabular}{lrllll}
\toprule
Detector & Yield & 7B + LoRA v2 & GBM plain & GBM $K{=}4$ & GBM sign \\
\midrule
\orc{} & 0.25 & 0.925 / 0.47 $^\dagger$ & 1.000 / 0.18 & 0.986 / 0.17 & 1.000 / 0.17 \\
 & 0.50 & 0.925 / 0.47 $^\dagger$ & 0.997 / 0.33 & 0.966 / 0.34 & 1.000 / 0.35 \\
 & 0.75 & 0.925 / 0.47 & 0.977 / 0.43 & 0.968 / 0.46 & 0.995 / 0.44 \\
 & 1.00 & 0.910 / 0.60 & 0.969 / 0.51 & 0.965 / 0.53 & 0.997 / 0.50 \\
 & 1.50 & 0.894 / 0.73 & 0.961 / 0.61 & 0.966 / 0.68 & 0.995 / 0.62 \\
 & 2.00 & 0.876 / 0.86 & 0.962 / 0.67 & 0.967 / 0.78 & 0.988 / 0.68 \\
 & 2.50 & 0.852 / 0.92 & 0.941 / 0.76 & 0.948 / 0.87 & 0.963 / 0.80 \\
 & 3.00 & 0.831 / 0.96 & 0.926 / 0.82 & 0.855 / 0.91 & 0.953 / 0.83 \\
 & 3.50 & 0.812 / 0.98 & 0.904 / 0.88 & 0.762 / 0.91 & 0.917 / 0.85 \\
 & 3.76 & 0.802 / 0.99 & 0.842 / 0.88 & -- & 0.889 / 0.86 \\
 & 4.00 & 0.786 / 0.99 & 0.795 / 0.88 & -- & 0.848 / 0.86 \\
\midrule
\rz{} & 0.25 & 0.877 / 0.37 $^\dagger$ & 0.969 / 0.19 & 0.955 / 0.19 & 0.985 / 0.21 \\
 & 0.50 & 0.877 / 0.37 $^\dagger$ & 0.921 / 0.32 & 0.914 / 0.35 & 0.985 / 0.41 \\
 & 0.75 & 0.846 / 0.54 & 0.864 / 0.44 & 0.902 / 0.47 & 0.968 / 0.55 \\
 & 1.00 & 0.828 / 0.64 & 0.891 / 0.52 & 0.894 / 0.54 & 0.966 / 0.68 \\
 & 1.50 & 0.805 / 0.78 & 0.872 / 0.64 & 0.882 / 0.71 & 0.775 / 0.88 \\
 & 2.00 & 0.769 / 0.87 & 0.858 / 0.78 & 0.839 / 0.82 & -- \\
 & 2.50 & 0.722 / 0.92 & 0.815 / 0.86 & 0.716 / 0.90 & -- \\
 & 3.00 & 0.671 / 0.94 & 0.746 / 0.91 & 0.618 / 0.95 & -- \\
 & 3.50 & 0.618 / 0.95 & 0.682 / 0.95 & 0.537 / 0.97 & -- \\
 & 4.00 & 0.570 / 0.96 & 0.625 / 0.97 & 0.478 / 0.98 & -- \\
 & 4.07 & 0.565 / 0.96 & 0.619 / 0.97 & -- & -- \\
\midrule
\tm{} & 0.25 & 0.125 / 0.42 $^\dagger$ & 0.476 / 0.14 & 0.602 / 0.16 & 0.612 / 0.15 \\
 & 0.50 & 0.125 / 0.42 $^\dagger$ & 0.375 / 0.25 & 0.401 / 0.29 & 0.378 / 0.31 \\
 & 0.75 & 0.123 / 0.48 & 0.343 / 0.32 & 0.290 / 0.38 & 0.259 / 0.47 \\
 & 1.00 & 0.118 / 0.62 & 0.286 / 0.40 & 0.226 / 0.49 & 0.216 / 0.63 \\
 & 1.50 & 0.113 / 0.76 & 0.209 / 0.60 & 0.161 / 0.72 & 0.161 / 0.82 \\
 & 2.00 & 0.109 / 0.88 & 0.160 / 0.72 & 0.133 / 0.82 & 0.128 / 0.90 \\
 & 2.50 & 0.104 / 0.92 & 0.136 / 0.80 & 0.110 / 0.88 & 0.103 / 0.97 \\
 & 3.00 & 0.096 / 0.94 & 0.117 / 0.88 & 0.098 / 0.95 & -- \\
 & 3.50 & 0.091 / 0.96 & 0.104 / 0.94 & 0.093 / 0.98 & -- \\
 & 3.69 & 0.090 / 0.96 & 0.101 / 0.95 & 0.093 / 0.99 & -- \\
 & 4.00 & 0.088 / 0.97 & 0.095 / 0.97 & -- & -- \\
\bottomrule
\end{tabular}
\caption{Test split, \tca{}, post hoc. Strict micro precision / coverage against yield (claims per event): the fine-tuned 7B model ranked by agreement, the scripts ranked by the development-trained gradient-boosted (GBM) ranker. $^\dagger$: below the model's lowest attainable yield; the value is held at its top agreement level and is not a real operating point. --: no operating point of that arm at that yield.}
\label{tab:yield}
\end{table}

\paragraph{Retraining shift.}
Table~\ref{tab:retrain} compares the original adapters with the retrained ones used in this paper on the same development events, with the fixed scorer and micro precision averaged over three sampling seeds. For the fine-tuned 7B model under \tca{} the shift is $-$0.016 under \orc{} and $-$0.003 under \rz{}; across the two models and two conditions it reaches 0.032 in size, larger than the spread of at most 0.008 across sampling seeds of a single adapter. The original adapters' raw outputs were not kept, so they cannot be rescored with the strict scorer, and their test-split micro precision cannot be computed.

\begin{table}[h]
\centering
\footnotesize
\begin{tabular}{llrrr}
\toprule
Model & Condition & \orc{} & \rz{} & LSTM$^*$ \\
\midrule
7B & table\_cite+abstain & 0.746$\to$0.730 ($-$0.016) & $-$0.003 & +0.004 \\
7B & table\_cite & $-$0.018 & $-$0.032 & +0.005 \\
3B & table\_cite+abstain & +0.007 & +0.007 & +0.016 \\
3B & table\_cite & +0.007 & +0.006 & +0.013 \\
\bottomrule
\end{tabular}
\caption{Development split, fixed scorer, micro precision, mean over three sampling seeds: original adapter $\to$ retrained adapter, or the shift alone. $^*$The original adapters were scored on the static-threshold LSTM detector's tables from the original LSTM bank, the retrained ones on those from the retrained bank.}
\label{tab:retrain}
\end{table}

\paragraph{Stratified bootstrap.}
Resampling events within Mission1, Mission2 and the synthetic series changes no strict-scorer interval's exclusion of zero: not for the matched-yield differences between the thinned model and $K{=}4$ at full output (Table~\ref{tab:strat}), whose point estimates within the synthetic stratum are slightly negative under all three detectors ($-$0.036 under \orc{}, $-$0.028 under \rz{} and $-$0.036 under \tm{}), not for the ranked scripts of Table~\ref{tab:ranker}, and not for the full-output contrasts (Table~\ref{tab:strat-full}).
At full output, on strict micro precision, the sign-rule variant is ahead of the fine-tuned 7B model under \orc{} by 0.097 [0.066, 0.129] and under \rz{} by 0.161 [0.114, 0.207], no difference from $K{=}4$ is detectable under either, and under \rz{} the model is ahead of the plain script by 0.052 [0.035, 0.069]. Under \tm{} every script is slightly ahead of the model on strict micro precision, by 0.010 to 0.027.

\begin{table}[h]
\centering
\footnotesize
\begin{tabular}{llll}
\toprule
Detector & $\Delta$ strict (event bootstrap) & $\Delta$ strict (stratified) & $\Delta$ fixed (stratified) \\
\midrule
\orc{} & +0.078 [+0.053, +0.101] & +0.078 [+0.053, +0.100] & +0.097 [+0.073, +0.119] \\
\rz{} & +0.094 [+0.066, +0.122] & +0.094 [+0.067, +0.121] & +0.100 [+0.074, +0.128] \\
\tm{} & $-$0.003 [$-$0.015, +0.010] & $-$0.003 [$-$0.015, +0.008] & +0.013 [+0.000, +0.026] \\
\bottomrule
\end{tabular}
\caption{Test split, \tca{}, micro precision: the fine-tuned 7B model thinned by agreement to $K{=}4$'s yield minus $K{=}4$ at full output, with the plain event bootstrap and with events resampled within Mission1, Mission2 and the synthetic series (2000 resamples each).}
\label{tab:strat}
\end{table}

\begin{table}[h]
\centering
\scriptsize
\setlength{\tabcolsep}{2pt}
\begin{tabular}{llll}
\toprule
Detector & Script & $\Delta$ strict (event / stratified CI) & $\Delta$ fixed (event / stratified CI) \\
\midrule
\orc{} & plain & +0.004 [$-$0.016, +0.023] / [$-$0.016, +0.024] & +0.019 [+0.001, +0.039] / [+0.001, +0.038] \\
\orc{} & free variant & $-$0.017 [$-$0.038, +0.005] / [$-$0.038, +0.004] & +0.001 [$-$0.020, +0.022] / [$-$0.020, +0.021] \\
\orc{} & $K{=}4$ & $-$0.014 [$-$0.037, +0.012] / [$-$0.038, +0.011] & +0.006 [$-$0.019, +0.031] / [$-$0.019, +0.031] \\
\orc{} & sign-rule & $-$0.097 [$-$0.129, $-$0.066] / [$-$0.128, $-$0.065] & $-$0.079 [$-$0.111, $-$0.048] / [$-$0.110, $-$0.048] \\
\midrule
\rz{} & plain & +0.052 [+0.035, +0.069] / [+0.033, +0.070] & +0.064 [+0.046, +0.082] / [+0.045, +0.083] \\
\rz{} & free variant & +0.034 [$-$0.018, +0.090] / [$-$0.022, +0.087] & +0.048 [$-$0.006, +0.105] / [$-$0.008, +0.101] \\
\rz{} & $K{=}4$ & $-$0.006 [$-$0.034, +0.022] / [$-$0.034, +0.024] & +0.008 [$-$0.021, +0.037] / [$-$0.019, +0.037] \\
\rz{} & sign-rule & $-$0.161 [$-$0.207, $-$0.114] / [$-$0.207, $-$0.114] & $-$0.147 [$-$0.194, $-$0.099] / [$-$0.194, $-$0.100] \\
\midrule
\tm{} & plain & $-$0.010 [$-$0.019, $-$0.002] / [$-$0.018, $-$0.003] & +0.026 [+0.014, +0.038] / [+0.015, +0.038] \\
\tm{} & free variant & $-$0.027 [$-$0.041, $-$0.012] / [$-$0.042, $-$0.012] & +0.010 [$-$0.007, +0.026] / [$-$0.006, +0.027] \\
\tm{} & $K{=}4$ & $-$0.017 [$-$0.028, $-$0.005] / [$-$0.029, $-$0.006] & +0.020 [+0.006, +0.034] / [+0.006, +0.034] \\
\tm{} & sign-rule & $-$0.024 [$-$0.040, $-$0.008] / [$-$0.040, $-$0.009] & +0.012 [$-$0.005, +0.030] / [$-$0.005, +0.030] \\
\bottomrule
\end{tabular}
\caption{Test split, \tca{}, full output, micro precision: the fine-tuned 7B model minus each script, with intervals from the plain event bootstrap and from events resampled within Mission1, Mission2 and the synthetic series (2000 resamples each).}
\label{tab:strat-full}
\end{table}

\paragraph{Lag tolerance.}
The strict scorer does not check a lag that a temporal relation states. As a sensitivity check, a copy of the strict scorer also requires a stated lag to fall within 60\,s or 25\% of the actual onset gap, whichever is larger. Of the 173{,}008 test claims rescored, 345 change from correct to incorrect, all of them temporal relations written by the prompted models; no fine-tuned model's or script's claim changes. Holm's correction still leaves 20 of the 24 strict-scorer and 21 of the 24 fixed-scorer comparisons with the plain script significant, the strict differences in that family move by at most 0.011, the prompted models' entries in the filtered-script comparison by at most 0.008, and all matched-yield and ranker results and all full-output contrasts between the fine-tuned 7B model and the scripts are unchanged.

\paragraph{Learned rankers on both sides.}
Tables~\ref{tab:pairings}, \ref{tab:dependence} and~\ref{tab:coverage} give the ranker comparison of Section~\ref{sec:filtered}, with learned rankers on both sides.

\begin{table}[h]
\centering
\footnotesize
\setlength{\tabcolsep}{3pt}
\resizebox{\linewidth}{!}{%
\begin{tabular}{lllllll}
\toprule
Detector & Script & Pairing (LoRA vs script) & PE $\Delta$ strict & PE $\Delta$ fixed & GL $\Delta$ strict & GL $\Delta$ fixed \\
\midrule
\orc{} & plain & agreement vs GBM & $-$0.004 [$-$0.021, +0.014] & +0.010 [$-$0.006, +0.027] & $-$0.040 [$-$0.092, +0.005] & $-$0.027 [$-$0.079, +0.018] \\
\orc{} & plain & LR vs LR & +0.015 [$-$0.006, +0.036] & +0.035 [+0.014, +0.056] & +0.014 [$-$0.012, +0.043] & +0.034 [+0.008, +0.063] \\
\orc{} & plain & GBM vs GBM (best vs best) & +0.017 [+0.002, +0.033] & +0.029 [+0.014, +0.045] & +0.054 [+0.000, +0.099] & +0.065 [+0.010, +0.111] \\
\orc{} & K=4 & agreement vs GBM & +0.039 [+0.015, +0.063] & +0.058 [+0.034, +0.081] & +0.078 [+0.053, +0.101] & +0.097 [+0.072, +0.120] \\
\orc{} & K=4 & LR vs LR & +0.044 [+0.021, +0.067] & +0.070 [+0.046, +0.093] & +0.100 [+0.075, +0.123] & +0.125 [+0.099, +0.150] \\
\orc{} & K=4 & GBM vs GBM (best vs best) & +0.081 [+0.057, +0.104] & +0.097 [+0.073, +0.122] & +0.172 [+0.145, +0.197] & +0.188 [+0.160, +0.215] \\
\orc{} & sign-rule & agreement vs GBM & $-$0.066 [$-$0.100, $-$0.032] & $-$0.048 [$-$0.080, $-$0.016] & $-$0.087 [$-$0.124, $-$0.046] & $-$0.068 [$-$0.103, $-$0.029] \\
\orc{} & sign-rule & LR vs LR & $-$0.037 [$-$0.070, $-$0.007] & $-$0.013 [$-$0.044, +0.016] & $-$0.038 [$-$0.071, $-$0.003] & $-$0.014 [$-$0.049, +0.021] \\
\orc{} & sign-rule & GBM vs GBM (best vs best) & +0.021 [$-$0.005, +0.047] & +0.038 [+0.013, +0.063] & +0.007 [$-$0.026, +0.046] & +0.024 [$-$0.009, +0.061] \\
\midrule
\rz{} & plain & agreement vs GBM & $-$0.010 [$-$0.029, +0.009] & $-$0.006 [$-$0.024, +0.014] & $-$0.054 [$-$0.078, $-$0.032] & $-$0.050 [$-$0.075, $-$0.027] \\
\rz{} & plain & LR vs LR & +0.035 [+0.017, +0.052] & +0.039 [+0.022, +0.056] & +0.038 [+0.014, +0.061] & +0.043 [+0.019, +0.068] \\
\rz{} & plain & GBM vs GBM (best vs best) & +0.014 [$-$0.005, +0.031] & +0.019 [$-$0.000, +0.037] & $-$0.008 [$-$0.028, +0.013] & $-$0.004 [$-$0.023, +0.018] \\
\rz{} & K=4 & agreement vs GBM & +0.040 [+0.011, +0.070] & +0.047 [+0.018, +0.076] & +0.094 [+0.066, +0.122] & +0.100 [+0.073, +0.129] \\
\rz{} & K=4 & LR vs LR & +0.061 [+0.031, +0.092] & +0.068 [+0.037, +0.099] & +0.112 [+0.080, +0.143] & +0.119 [+0.085, +0.150] \\
\rz{} & K=4 & GBM vs GBM (best vs best) & +0.059 [+0.032, +0.088] & +0.066 [+0.037, +0.095] & +0.140 [+0.110, +0.171] & +0.146 [+0.118, +0.179] \\
\rz{} & sign-rule & agreement vs GBM & $-$0.072 [$-$0.118, $-$0.025] & $-$0.065 [$-$0.111, $-$0.017] & n/r & n/r \\
\rz{} & sign-rule & LR vs LR & $-$0.041 [$-$0.086, +0.005] & $-$0.035 [$-$0.080, +0.011] & n/r & n/r \\
\rz{} & sign-rule & GBM vs GBM (best vs best) & $-$0.025 [$-$0.072, +0.022] & $-$0.018 [$-$0.065, +0.029] & n/r & n/r \\
\midrule
\tm{} & plain & agreement vs GBM & $-$0.001 [$-$0.010, +0.009] & +0.015 [+0.003, +0.025] & $-$0.011 [$-$0.024, +0.001] & +0.005 [$-$0.011, +0.018] \\
\tm{} & plain & LR vs LR & +0.010 [+0.001, +0.018] & +0.018 [+0.009, +0.028] & +0.022 [+0.007, +0.036] & +0.030 [+0.015, +0.045] \\
\tm{} & plain & GBM vs GBM (best vs best) & +0.001 [$-$0.007, +0.010] & +0.013 [+0.003, +0.024] & +0.006 [$-$0.006, +0.016] & +0.018 [+0.004, +0.030] \\
\tm{} & K=4 & agreement vs GBM & $-$0.005 [$-$0.015, +0.006] & +0.012 [$-$0.001, +0.024] & $-$0.003 [$-$0.015, +0.010] & +0.013 [$-$0.000, +0.027] \\
\tm{} & K=4 & LR vs LR & +0.004 [$-$0.009, +0.019] & +0.013 [$-$0.001, +0.028] & +0.006 [$-$0.008, +0.022] & +0.016 [+0.001, +0.032] \\
\tm{} & K=4 & GBM vs GBM (best vs best) & +0.004 [$-$0.009, +0.019] & +0.017 [+0.003, +0.032] & +0.013 [$-$0.002, +0.029] & +0.026 [+0.011, +0.043] \\
\tm{} & sign-rule & agreement vs GBM & $-$0.009 [$-$0.024, +0.008] & +0.008 [$-$0.009, +0.024] & n/r & n/r \\
\tm{} & sign-rule & LR vs LR & $-$0.000 [$-$0.017, +0.020] & +0.009 [$-$0.008, +0.029] & n/r & n/r \\
\tm{} & sign-rule & GBM vs GBM (best vs best) & +0.003 [$-$0.015, +0.022] & +0.015 [$-$0.004, +0.036] & n/r & n/r \\
\bottomrule
\end{tabular}}
\caption{Test split, \tca{}, post hoc. The fine-tuned 7B model minus a script at matched yield, with learned rankers on both sides, for three of the nine pairings: agreement against gradient boosting, and the pairings with the same ranker type on both sides; the best ranker by out-of-fold development score is gradient boosting (GBM) on both sides. PE: per-event matching, which caps each script event at the model's kept count and is not equal yield; GL: global thinning of both sides to $K{=}4$'s full yield; n/r: the script cannot reach that yield. Micro precision, paired event bootstrap (2000 resamples), unadjusted 95\% intervals, not corrected for multiplicity. The paired bootstrap resamples all scored events of each detector, $n = 292$ (\orc{}), 265 (\rz{}) and 294 (\tm{}).}
\label{tab:pairings}
\end{table}

\begin{table}[h]
\centering
\footnotesize
\setlength{\tabcolsep}{3pt}
\begin{tabular}{llcccccccccl}
\toprule
Detector & Script & \multicolumn{3}{c}{LoRA: agreement} & \multicolumn{3}{c}{LoRA: LR} & \multicolumn{3}{c}{LoRA: GBM} & Depends? \\
 & & LR & GBM & heur. & LR & GBM & heur. & LR & GBM & heur. & \\
\midrule
\orc{} & plain & =/= & =/= & =/L & =/= & =/= & =/L & L/L & L/L & L/L & yes (lead, n.d.) \\
 & K=4 & L/L & L/L & L/L & L/L & L/L & L/L & L/L & L/L & L/L & no: LoRA lead \\
 & sign-rule & S/S & S/S & =/= & S/S & S/S & =/= & L/L & =/= & L/L & yes (lead, script lead, n.d.) \\
\midrule
\rz{} & plain & L/= & =/S & L/L & L/L & =/S & L/L & L/L & =/= & L/L & yes (lead, script lead, n.d.) \\
 & K=4 & L/L & L/L & L/L & L/L & L/L & L/L & L/L & L/L & L/L & no: LoRA lead \\
 & sign-rule & S/– & S/– & S/– & =/– & =/– & =/– & =/– & =/– & =/– & yes (script lead, n.d.) \\
\midrule
\tm{} & plain & =/= & =/= & =/S & L/L & =/= & L/= & =/L & =/= & =/= & yes (lead, script lead, n.d.) \\
 & K=4 & =/= & =/= & =/= & =/= & =/= & =/= & =/= & =/= & =/= & no: n.d. \\
 & sign-rule & =/– & =/– & =/– & =/– & =/– & =/– & =/– & =/– & =/– & no: n.d. \\
\bottomrule
\end{tabular}
\caption{Test split, \tca{}, post hoc. Ranker dependence of the fine-tuned 7B model minus a script, strict micro precision, for the nine pairings of the model's ranking (agreement, logistic regression, gradient boosting) with the script's ranking (logistic regression, gradient boosting, best single heuristic). Each cell gives per-event / global thinning: L, the interval is above zero (model lead); =, the interval includes zero; S, the interval is below zero (script lead); n.d., no detectable difference; --, the script cannot reach $K{=}4$'s yield. The paired bootstrap resamples all scored events of each detector, $n = 292$ (\orc{}), 265 (\rz{}) and 294 (\tm{}).}
\label{tab:dependence}
\end{table}

\begin{table}[h]
\centering
\footnotesize
\setlength{\tabcolsep}{3pt}
\begin{tabular}{llcccccc}
\toprule
Detector & Yield & LoRA agr. & LoRA GBM & plain GBM & plain LR & sign GBM & gap (best vs best) \\
\midrule
\orc{} & 1.0 & 0.596 & 0.562 & 0.514 & 0.540 & 0.503 & +0.048 [$-$0.005, +0.103] \\
 & 2.0 & 0.861 & 0.821 & 0.671 & 0.760 & 0.685 & +0.150 [+0.105, +0.184] \\
 & 3.76 (matched) & 0.991 & 0.977 & 0.880 & 0.863 & 0.860 & +0.097 [+0.057, +0.140] \\
\midrule
\rz{} & 1.0 & 0.642 & 0.557 & 0.515 & 0.589 & 0.679 & +0.042 [$-$0.001, +0.073] \\
 & 2.0 & 0.868 & 0.848 & 0.785 & 0.841 & n/r & +0.063 [+0.026, +0.097] \\
 & 4.07 (matched) & 0.962 & 0.960 & 0.974 & 0.958 & n/r & $-$0.014 [$-$0.033, +0.008] \\
\midrule
\tm{} & 1.0 & 0.616 & 0.394 & 0.398 & 0.568 & 0.632 & $-$0.004 [$-$0.060, +0.049] \\
 & 2.0 & 0.881 & 0.584 & 0.718 & 0.861 & 0.901 & $-$0.134 [$-$0.183, $-$0.045] \\
 & 3.69 (matched) & 0.961 & 0.961 & 0.952 & 0.963 & n/r & +0.009 [$-$0.014, +0.038] \\
\bottomrule
\end{tabular}
\caption{Test split, \tca{}, post hoc. Coverage at 1.0 and 2.0 claims per event and at the matched yield ($K{=}4$'s full yield), with global thinning: the fine-tuned 7B model ranked by agreement or by its gradient-boosted (GBM) ranker, and the scripts ranked by GBM or logistic regression (LR). The gap is the model ranked by GBM minus the plain script ranked by GBM (best against best), with a 95\% interval. n/r: not reachable. The paired bootstrap resamples all scored events of each detector, $n = 292$ (\orc{}), 265 (\rz{}) and 294 (\tm{}).}
\label{tab:coverage}
\end{table}

\paragraph{All ranker pairings and yields below the matched yield.}
Tables~\ref{tab:allpair} and~\ref{tab:allpair-tm} give all nine ranker pairings for each script and detector at the matched yield, and Table~\ref{tab:below} gives the symmetric pairings below the matched yield, with both sides thinned globally to 1, 2 or 3 claims per event.

\begin{table}[h]
\centering
\footnotesize
\setlength{\tabcolsep}{3pt}
\begin{tabular}{llllll}
\toprule
Detector & Script & LoRA ranker & Script ranker & PE $\Delta$ strict & GL $\Delta$ strict \\
\midrule
\orc{} & plain & agreement & LR & +0.012 [$-$0.009, +0.032] & $-$0.008 [$-$0.039, +0.024] \\
 &  &  & GBM & $-$0.004 [$-$0.021, +0.014] & $-$0.040 [$-$0.092, +0.005] \\
 &  &  & heuristic & +0.014 [$-$0.007, +0.035] & +0.038 [+0.006, +0.064]$^{\uparrow}$ \\
 &  & LR & LR & +0.015 [$-$0.006, +0.036] & +0.014 [$-$0.012, +0.043] \\
 &  &  & GBM & $-$0.015 [$-$0.035, +0.005] & $-$0.018 [$-$0.068, +0.025] \\
 &  &  & heuristic & +0.007 [$-$0.014, +0.028] & +0.060 [+0.030, +0.085]$^{\uparrow}$ \\
 &  & GBM & LR & +0.045 [+0.027, +0.064]$^{\uparrow}$ & +0.086 [+0.059, +0.114]$^{\uparrow}$ \\
 &  &  & GBM & +0.017 [+0.002, +0.033]$^{\uparrow}$ & +0.054 [+0.000, +0.099]$^{\uparrow}$ \\
 &  &  & heuristic & +0.040 [+0.022, +0.058]$^{\uparrow}$ & +0.132 [+0.102, +0.156]$^{\uparrow}$ \\
\cmidrule(l){2-6}
 & $K{=}4$ & agreement & LR & +0.041 [+0.017, +0.065]$^{\uparrow}$ & +0.078 [+0.053, +0.101]$^{\uparrow}$ \\
 &  &  & GBM & +0.039 [+0.015, +0.063]$^{\uparrow}$ & +0.078 [+0.053, +0.101]$^{\uparrow}$ \\
 &  &  & heuristic & +0.043 [+0.019, +0.067]$^{\uparrow}$ & +0.078 [+0.053, +0.101]$^{\uparrow}$ \\
 &  & LR & LR & +0.044 [+0.021, +0.067]$^{\uparrow}$ & +0.100 [+0.075, +0.123]$^{\uparrow}$ \\
 &  &  & GBM & +0.039 [+0.015, +0.062]$^{\uparrow}$ & +0.100 [+0.075, +0.123]$^{\uparrow}$ \\
 &  &  & heuristic & +0.043 [+0.019, +0.066]$^{\uparrow}$ & +0.100 [+0.075, +0.123]$^{\uparrow}$ \\
 &  & GBM & LR & +0.085 [+0.062, +0.109]$^{\uparrow}$ & +0.172 [+0.145, +0.197]$^{\uparrow}$ \\
 &  &  & GBM & +0.081 [+0.057, +0.104]$^{\uparrow}$ & +0.172 [+0.145, +0.197]$^{\uparrow}$ \\
 &  &  & heuristic & +0.085 [+0.061, +0.109]$^{\uparrow}$ & +0.172 [+0.145, +0.197]$^{\uparrow}$ \\
\cmidrule(l){2-6}
 & sign-rule & agreement & LR & $-$0.053 [$-$0.089, $-$0.019]$^{\downarrow}$ & $-$0.059 [$-$0.098, $-$0.023]$^{\downarrow}$ \\
 &  &  & GBM & $-$0.066 [$-$0.100, $-$0.032]$^{\downarrow}$ & $-$0.087 [$-$0.124, $-$0.046]$^{\downarrow}$ \\
 &  &  & heuristic & $-$0.027 [$-$0.062, +0.009] & $-$0.001 [$-$0.039, +0.034] \\
 &  & LR & LR & $-$0.037 [$-$0.070, $-$0.007]$^{\downarrow}$ & $-$0.038 [$-$0.071, $-$0.003]$^{\downarrow}$ \\
 &  &  & GBM & $-$0.048 [$-$0.079, $-$0.020]$^{\downarrow}$ & $-$0.065 [$-$0.100, $-$0.022]$^{\downarrow}$ \\
 &  &  & heuristic & $-$0.017 [$-$0.051, +0.014] & +0.021 [$-$0.017, +0.056] \\
 &  & GBM & LR & +0.030 [+0.002, +0.057]$^{\uparrow}$ & +0.034 [+0.002, +0.065]$^{\uparrow}$ \\
 &  &  & GBM & +0.021 [$-$0.005, +0.047] & +0.007 [$-$0.026, +0.046] \\
 &  &  & heuristic & +0.053 [+0.023, +0.080]$^{\uparrow}$ & +0.092 [+0.058, +0.125]$^{\uparrow}$ \\
\midrule
\rz{} & plain & agreement & LR & +0.027 [+0.009, +0.045]$^{\uparrow}$ & +0.020 [$-$0.006, +0.049] \\
 &  &  & GBM & $-$0.010 [$-$0.029, +0.009] & $-$0.054 [$-$0.078, $-$0.032]$^{\downarrow}$ \\
 &  &  & heuristic & +0.060 [+0.037, +0.084]$^{\uparrow}$ & +0.097 [+0.064, +0.131]$^{\uparrow}$ \\
 &  & LR & LR & +0.035 [+0.017, +0.052]$^{\uparrow}$ & +0.038 [+0.014, +0.061]$^{\uparrow}$ \\
 &  &  & GBM & $-$0.002 [$-$0.019, +0.015] & $-$0.035 [$-$0.059, $-$0.017]$^{\downarrow}$ \\
 &  &  & heuristic & +0.060 [+0.038, +0.081]$^{\uparrow}$ & +0.115 [+0.078, +0.150]$^{\uparrow}$ \\
 &  & GBM & LR & +0.053 [+0.033, +0.072]$^{\uparrow}$ & +0.065 [+0.042, +0.094]$^{\uparrow}$ \\
 &  &  & GBM & +0.014 [$-$0.005, +0.031] & $-$0.008 [$-$0.028, +0.013] \\
 &  &  & heuristic & +0.075 [+0.052, +0.097]$^{\uparrow}$ & +0.142 [+0.107, +0.180]$^{\uparrow}$ \\
\cmidrule(l){2-6}
 & $K{=}4$ & agreement & LR & +0.053 [+0.024, +0.083]$^{\uparrow}$ & +0.094 [+0.066, +0.122]$^{\uparrow}$ \\
 &  &  & GBM & +0.040 [+0.011, +0.070]$^{\uparrow}$ & +0.094 [+0.066, +0.122]$^{\uparrow}$ \\
 &  &  & heuristic & +0.056 [+0.027, +0.086]$^{\uparrow}$ & +0.094 [+0.066, +0.122]$^{\uparrow}$ \\
 &  & LR & LR & +0.061 [+0.031, +0.092]$^{\uparrow}$ & +0.112 [+0.080, +0.143]$^{\uparrow}$ \\
 &  &  & GBM & +0.049 [+0.020, +0.080]$^{\uparrow}$ & +0.112 [+0.080, +0.143]$^{\uparrow}$ \\
 &  &  & heuristic & +0.061 [+0.032, +0.092]$^{\uparrow}$ & +0.112 [+0.080, +0.143]$^{\uparrow}$ \\
 &  & GBM & LR & +0.073 [+0.045, +0.103]$^{\uparrow}$ & +0.140 [+0.110, +0.171]$^{\uparrow}$ \\
 &  &  & GBM & +0.059 [+0.032, +0.088]$^{\uparrow}$ & +0.140 [+0.110, +0.171]$^{\uparrow}$ \\
 &  &  & heuristic & +0.073 [+0.044, +0.101]$^{\uparrow}$ & +0.140 [+0.110, +0.171]$^{\uparrow}$ \\
\cmidrule(l){2-6}
 & sign-rule & agreement & LR & $-$0.066 [$-$0.112, $-$0.019]$^{\downarrow}$ & n/r \\
 &  &  & GBM & $-$0.072 [$-$0.118, $-$0.025]$^{\downarrow}$ & n/r \\
 &  &  & heuristic & $-$0.071 [$-$0.118, $-$0.025]$^{\downarrow}$ & n/r \\
 &  & LR & LR & $-$0.041 [$-$0.086, +0.005] & n/r \\
 &  &  & GBM & $-$0.043 [$-$0.088, +0.003] & n/r \\
 &  &  & heuristic & $-$0.043 [$-$0.088, +0.003] & n/r \\
 &  & GBM & LR & $-$0.020 [$-$0.066, +0.027] & n/r \\
 &  &  & GBM & $-$0.025 [$-$0.072, +0.022] & n/r \\
 &  &  & heuristic & $-$0.025 [$-$0.072, +0.022] & n/r \\
\bottomrule
\end{tabular}
\caption{Test split, \tca{}, post hoc. All nine ranker pairings, oracle and robust $z$ detectors: the fine-tuned 7B model minus a script at matched yield, strict micro precision, for the model's ranking (agreement, logistic regression, gradient boosting) and the script's ranking (logistic regression, gradient boosting, the best single heuristic). PE: per-event matching to the model's per-event kept count, which is not equal yield; GL: global thinning of both sides to $K{=}4$'s full yield; n/r: the script cannot reach that yield. $\uparrow$: the interval is above zero (model ahead); $\downarrow$: the interval is below zero (script ahead). Paired event bootstrap (2000 resamples), unadjusted 95\% intervals. The paired bootstrap resamples all scored events of each detector, $n = 292$ (\orc{}) and 265 (\rz{}).}
\label{tab:allpair}
\end{table}

\begin{table}[h]
\centering
\footnotesize
\setlength{\tabcolsep}{3pt}
\begin{tabular}{llllll}
\toprule
Detector & Script & LoRA ranker & Script ranker & PE $\Delta$ strict & GL $\Delta$ strict \\
\midrule
\tm{} & plain & agreement & LR & +0.001 [$-$0.007, +0.009] & +0.012 [$-$0.002, +0.026] \\
 &  &  & GBM & $-$0.001 [$-$0.010, +0.009] & $-$0.011 [$-$0.024, +0.001] \\
 &  &  & heuristic & +0.005 [$-$0.005, +0.015] & $-$0.015 [$-$0.029, $-$0.002]$^{\downarrow}$ \\
 &  & LR & LR & +0.010 [+0.001, +0.018]$^{\uparrow}$ & +0.022 [+0.007, +0.036]$^{\uparrow}$ \\
 &  &  & GBM & +0.003 [$-$0.006, +0.013] & $-$0.001 [$-$0.014, +0.010] \\
 &  &  & heuristic & +0.013 [+0.003, +0.025]$^{\uparrow}$ & $-$0.006 [$-$0.018, +0.007] \\
 &  & GBM & LR & +0.004 [$-$0.005, +0.014] & +0.029 [+0.013, +0.044]$^{\uparrow}$ \\
 &  &  & GBM & +0.001 [$-$0.007, +0.010] & +0.006 [$-$0.006, +0.016] \\
 &  &  & heuristic & +0.008 [$-$0.004, +0.020] & +0.001 [$-$0.011, +0.013] \\
\cmidrule(l){2-6}
 & $K{=}4$ & agreement & LR & $-$0.002 [$-$0.013, +0.010] & $-$0.003 [$-$0.015, +0.010] \\
 &  &  & GBM & $-$0.005 [$-$0.015, +0.006] & $-$0.003 [$-$0.015, +0.010] \\
 &  &  & heuristic & +0.002 [$-$0.009, +0.014] & $-$0.003 [$-$0.015, +0.010] \\
 &  & LR & LR & +0.004 [$-$0.009, +0.019] & +0.006 [$-$0.008, +0.022] \\
 &  &  & GBM & +0.005 [$-$0.008, +0.020] & +0.006 [$-$0.008, +0.022] \\
 &  &  & heuristic & +0.011 [$-$0.002, +0.026] & +0.006 [$-$0.008, +0.022] \\
 &  & GBM & LR & +0.005 [$-$0.008, +0.020] & +0.013 [$-$0.002, +0.029] \\
 &  &  & GBM & +0.004 [$-$0.009, +0.019] & +0.013 [$-$0.002, +0.029] \\
 &  &  & heuristic & +0.008 [$-$0.005, +0.022] & +0.013 [$-$0.002, +0.029] \\
\cmidrule(l){2-6}
 & sign-rule & agreement & LR & $-$0.008 [$-$0.023, +0.009] & n/r \\
 &  &  & GBM & $-$0.009 [$-$0.024, +0.008] & n/r \\
 &  &  & heuristic & $-$0.006 [$-$0.021, +0.011] & n/r \\
 &  & LR & LR & $-$0.000 [$-$0.017, +0.020] & n/r \\
 &  &  & GBM & $-$0.001 [$-$0.018, +0.018] & n/r \\
 &  &  & heuristic & +0.002 [$-$0.015, +0.021] & n/r \\
 &  & GBM & LR & +0.003 [$-$0.015, +0.022] & n/r \\
 &  &  & GBM & +0.003 [$-$0.015, +0.022] & n/r \\
 &  &  & heuristic & +0.006 [$-$0.011, +0.025] & n/r \\
\bottomrule
\end{tabular}
\caption{Test split, \tca{}, post hoc. All nine ranker pairings, Telemanom: the fine-tuned 7B model minus a script at matched yield, strict micro precision, for the model's ranking (agreement, logistic regression, gradient boosting) and the script's ranking (logistic regression, gradient boosting, the best single heuristic). PE: per-event matching to the model's per-event kept count, which is not equal yield; GL: global thinning of both sides to $K{=}4$'s full yield; n/r: the script cannot reach that yield. $\uparrow$: the interval is above zero (model ahead); $\downarrow$: the interval is below zero (script ahead). Paired event bootstrap (2000 resamples), unadjusted 95\% intervals. The paired bootstrap resamples all scored events, $n = 294$.}
\label{tab:allpair-tm}
\end{table}

\begin{table}[h]
\centering
\footnotesize
\setlength{\tabcolsep}{3pt}
\resizebox{\linewidth}{!}{%
\begin{tabular}{lllllll}
\toprule
Detector & Yield & Script & Pairing & $\Delta$ strict & $\Delta$ fixed & coverage gap \\
\midrule
\orc{} & 1.0 & plain & GBM vs GBM & +0.001 [$-$0.022, +0.022] & +0.002 [$-$0.021, +0.023] & +0.048 [$-$0.005, +0.103] \\
 &  & plain & LR vs LR & +0.041 [$-$0.009, +0.093] & +0.056 [+0.007, +0.105]$^{\uparrow}$ & +0.077 [+0.018, +0.153] \\
 &  & $K{=}4$ & GBM vs GBM & +0.005 [$-$0.014, +0.023] & +0.007 [$-$0.013, +0.024] & +0.033 [$-$0.011, +0.069] \\
 &  & $K{=}4$ & LR vs LR & +0.008 [$-$0.032, +0.051] & +0.032 [$-$0.003, +0.073] & +0.045 [$-$0.016, +0.102] \\
 &  & sign-rule & GBM vs GBM & $-$0.026 [$-$0.048, $-$0.011]$^{\downarrow}$ & $-$0.025 [$-$0.046, $-$0.010]$^{\downarrow}$ & +0.059 [+0.001, +0.099] \\
 &  & sign-rule & LR vs LR & $-$0.058 [$-$0.095, $-$0.021]$^{\downarrow}$ & $-$0.033 [$-$0.067, $-$0.000]$^{\downarrow}$ & +0.084 [+0.036, +0.135] \\
\cmidrule(l){2-7}
 & 2.0 & plain & GBM vs GBM & $-$0.008 [$-$0.024, +0.014] & $-$0.006 [$-$0.022, +0.015] & +0.150 [+0.105, +0.184] \\
 &  & plain & LR vs LR & $-$0.004 [$-$0.034, +0.023] & +0.014 [$-$0.013, +0.041] & +0.097 [+0.054, +0.137] \\
 &  & $K{=}4$ & GBM vs GBM & $-$0.013 [$-$0.030, +0.002] & $-$0.011 [$-$0.027, +0.003] & +0.037 [$-$0.003, +0.068] \\
 &  & $K{=}4$ & LR vs LR & $-$0.023 [$-$0.052, $-$0.001]$^{\downarrow}$ & +0.000 [$-$0.025, +0.022] & +0.012 [$-$0.024, +0.051] \\
 &  & sign-rule & GBM vs GBM & $-$0.034 [$-$0.053, $-$0.010]$^{\downarrow}$ & $-$0.031 [$-$0.051, $-$0.008]$^{\downarrow}$ & +0.136 [+0.080, +0.171] \\
 &  & sign-rule & LR vs LR & $-$0.078 [$-$0.107, $-$0.051]$^{\downarrow}$ & $-$0.055 [$-$0.081, $-$0.030]$^{\downarrow}$ & +0.097 [+0.053, +0.137] \\
\cmidrule(l){2-7}
 & 3.0 & plain & GBM vs GBM & +0.001 [$-$0.015, +0.016] & +0.003 [$-$0.013, +0.017] & +0.134 [+0.100, +0.174] \\
 &  & plain & LR vs LR & +0.000 [$-$0.022, +0.027] & +0.018 [$-$0.003, +0.043] & +0.094 [+0.059, +0.139] \\
 &  & $K{=}4$ & GBM vs GBM & +0.072 [+0.021, +0.115]$^{\uparrow}$ & +0.076 [+0.026, +0.122]$^{\uparrow}$ & +0.047 [+0.018, +0.076] \\
 &  & $K{=}4$ & LR vs LR & +0.015 [$-$0.014, +0.050] & +0.038 [+0.007, +0.075]$^{\uparrow}$ & +0.067 [+0.037, +0.097] \\
 &  & sign-rule & GBM vs GBM & $-$0.026 [$-$0.044, +0.001] & $-$0.021 [$-$0.039, +0.006] & +0.130 [+0.095, +0.170] \\
 &  & sign-rule & LR vs LR & $-$0.060 [$-$0.094, $-$0.024]$^{\downarrow}$ & $-$0.037 [$-$0.070, $-$0.003]$^{\downarrow}$ & +0.115 [+0.078, +0.152] \\
\midrule
\rz{} & 1.0 & plain & GBM vs GBM & +0.054 [+0.022, +0.096]$^{\uparrow}$ & +0.054 [+0.022, +0.096]$^{\uparrow}$ & +0.042 [$-$0.001, +0.073] \\
 &  & plain & LR vs LR & +0.150 [+0.103, +0.215]$^{\uparrow}$ & +0.146 [+0.099, +0.209]$^{\uparrow}$ & +0.040 [$-$0.014, +0.104] \\
 &  & $K{=}4$ & GBM vs GBM & +0.051 [+0.023, +0.086]$^{\uparrow}$ & +0.051 [+0.023, +0.086]$^{\uparrow}$ & +0.014 [$-$0.022, +0.044] \\
 &  & $K{=}4$ & LR vs LR & +0.147 [+0.089, +0.221]$^{\uparrow}$ & +0.147 [+0.089, +0.221]$^{\uparrow}$ & +0.036 [$-$0.014, +0.085] \\
 &  & sign-rule & GBM vs GBM & $-$0.021 [$-$0.048, +0.015] & $-$0.021 [$-$0.048, +0.015] & $-$0.122 [$-$0.166, $-$0.081] \\
 &  & sign-rule & LR vs LR & $-$0.039 [$-$0.092, +0.024] & $-$0.039 [$-$0.092, +0.024] & $-$0.047 [$-$0.094, $-$0.004] \\
\cmidrule(l){2-7}
 & 2.0 & plain & GBM vs GBM & +0.026 [$-$0.000, +0.062] & +0.026 [$-$0.000, +0.062] & +0.063 [+0.026, +0.097] \\
 &  & plain & LR vs LR & +0.135 [+0.089, +0.170]$^{\uparrow}$ & +0.133 [+0.088, +0.168]$^{\uparrow}$ & +0.022 [$-$0.019, +0.063] \\
 &  & $K{=}4$ & GBM vs GBM & +0.045 [+0.016, +0.084]$^{\uparrow}$ & +0.045 [+0.016, +0.084]$^{\uparrow}$ & +0.026 [$-$0.013, +0.057] \\
 &  & $K{=}4$ & LR vs LR & +0.103 [+0.060, +0.139]$^{\uparrow}$ & +0.103 [+0.060, +0.139]$^{\uparrow}$ & +0.040 [$-$0.001, +0.079] \\
 &  & sign-rule & GBM vs GBM & n/r & & \\
 &  & sign-rule & LR vs LR & n/r & & \\
\cmidrule(l){2-7}
 & 3.0 & plain & GBM vs GBM & +0.005 [$-$0.019, +0.033] & +0.005 [$-$0.019, +0.033] & +0.020 [$-$0.002, +0.045] \\
 &  & plain & LR vs LR & +0.096 [+0.066, +0.125]$^{\uparrow}$ & +0.098 [+0.067, +0.126]$^{\uparrow}$ & +0.005 [$-$0.026, +0.037] \\
 &  & $K{=}4$ & GBM vs GBM & +0.134 [+0.102, +0.169]$^{\uparrow}$ & +0.136 [+0.103, +0.172]$^{\uparrow}$ & $-$0.022 [$-$0.049, +0.001] \\
 &  & $K{=}4$ & LR vs LR & +0.122 [+0.090, +0.155]$^{\uparrow}$ & +0.125 [+0.092, +0.158]$^{\uparrow}$ & $-$0.006 [$-$0.038, +0.023] \\
 &  & sign-rule & GBM vs GBM & n/r & & \\
 &  & sign-rule & LR vs LR & n/r & & \\
\midrule
\tm{} & 1.0 & plain & GBM vs GBM & +0.002 [$-$0.045, +0.051] & +0.019 [$-$0.030, +0.068] & $-$0.004 [$-$0.060, +0.049] \\
 &  & plain & LR vs LR & +0.014 [$-$0.026, +0.051] & +0.011 [$-$0.029, +0.049] & +0.002 [$-$0.037, +0.052] \\
 &  & $K{=}4$ & GBM vs GBM & +0.062 [+0.009, +0.122]$^{\uparrow}$ & +0.082 [+0.030, +0.139]$^{\uparrow}$ & $-$0.099 [$-$0.159, $-$0.046] \\
 &  & $K{=}4$ & LR vs LR & +0.011 [$-$0.032, +0.052] & +0.008 [$-$0.034, +0.051] & $-$0.015 [$-$0.060, +0.040] \\
 &  & sign-rule & GBM vs GBM & +0.072 [+0.016, +0.143]$^{\uparrow}$ & +0.093 [+0.035, +0.161]$^{\uparrow}$ & $-$0.238 [$-$0.284, $-$0.177] \\
 &  & sign-rule & LR vs LR & $-$0.065 [$-$0.117, $-$0.013]$^{\downarrow}$ & $-$0.063 [$-$0.116, $-$0.012]$^{\downarrow}$ & $-$0.027 [$-$0.074, +0.024] \\
\cmidrule(l){2-7}
 & 2.0 & plain & GBM vs GBM & +0.012 [$-$0.012, +0.037] & +0.028 [+0.002, +0.054]$^{\uparrow}$ & $-$0.134 [$-$0.183, $-$0.045] \\
 &  & plain & LR vs LR & +0.020 [$-$0.004, +0.046] & +0.021 [$-$0.003, +0.046] & +0.006 [$-$0.028, +0.048] \\
 &  & $K{=}4$ & GBM vs GBM & +0.039 [+0.009, +0.070]$^{\uparrow}$ & +0.056 [+0.026, +0.088]$^{\uparrow}$ & $-$0.237 [$-$0.292, $-$0.146] \\
 &  & $K{=}4$ & LR vs LR & +0.020 [$-$0.005, +0.042] & +0.022 [$-$0.004, +0.043] & +0.004 [$-$0.029, +0.045] \\
 &  & sign-rule & GBM vs GBM & +0.045 [+0.009, +0.084]$^{\uparrow}$ & +0.062 [+0.026, +0.101]$^{\uparrow}$ & $-$0.317 [$-$0.364, $-$0.225] \\
 &  & sign-rule & LR vs LR & $-$0.024 [$-$0.051, +0.003] & $-$0.023 [$-$0.051, +0.005] & $-$0.037 [$-$0.072, +0.005] \\
\cmidrule(l){2-7}
 & 3.0 & plain & GBM vs GBM & +0.005 [$-$0.012, +0.021] & +0.019 [+0.001, +0.037]$^{\uparrow}$ & +0.046 [$-$0.010, +0.075] \\
 &  & plain & LR vs LR & +0.030 [+0.012, +0.048]$^{\uparrow}$ & +0.031 [+0.013, +0.051]$^{\uparrow}$ & $-$0.007 [$-$0.032, +0.022] \\
 &  & $K{=}4$ & GBM vs GBM & +0.023 [+0.004, +0.045]$^{\uparrow}$ & +0.039 [+0.019, +0.061]$^{\uparrow}$ & $-$0.021 [$-$0.083, +0.015] \\
 &  & $K{=}4$ & LR vs LR & +0.016 [$-$0.004, +0.032] & +0.018 [$-$0.001, +0.035] & $-$0.012 [$-$0.038, +0.015] \\
 &  & sign-rule & GBM vs GBM & n/r & & \\
 &  & sign-rule & LR vs LR & n/r & & \\
\bottomrule
\end{tabular}}
\caption{Test split, \tca{}, post hoc. Symmetric pairings below the matched yield, with both sides thinned globally to 1.0, 2.0 or 3.0 claims per event: the fine-tuned 7B model minus a script, micro precision, with both sides ranked by gradient boosting (GBM) or both by logistic regression (LR). The coverage gap is the model's coverage minus the script's. $\uparrow$: the interval is above zero (model ahead); $\downarrow$: the interval is below zero (script ahead). n/r: the script cannot reach that yield. Paired event bootstrap (2000 resamples), unadjusted 95\% intervals. The paired bootstrap resamples all scored events of each detector, $n = 292$ (\orc{}), 265 (\rz{}) and 294 (\tm{}).}
\label{tab:below}
\end{table}

\section{Protocol History and Deviations}
\label{app:protocol}

\paragraph{Original study.}
The original study was preregistered in internally hash-frozen files and compared the cited conditions with a free-text baseline that saw downsampled raw values and no detector output.
On the locked test split, run once, the free-text baseline's claim precision under \orc{} was at most 0.041 for every model of that study, the cited condition was far above it, and the frozen test rule passed for every primary model; that rule was itself a revision, written after an earlier preregistered rule failed on the development split and frozen before the test.
That comparison could not tell whether the gain came from the language model, the evidence table or the citation requirement, which is what the present study addresses.
The original \tca{} test numbers of the four primary arms (3B, 7B, 3B + LoRA v2, 7B + LoRA v2) were 0.446, 0.582, 0.693 and 0.780 under \orc{}, 0.337, 0.421, 0.437 and 0.533 under \rz{}, and 0.106, 0.100, 0.112 and 0.114 under \tm{}.

\paragraph{Earlier deviations.}
The full deviation log of the original study (items 1 to 17) is in the repository and records each change with its date and reason.
Items 1 to 6 concern distractor channels, perturbations and model options of the first development runs.
The later items fix, among others, an eligibility caveat that leaves OPS-SAT development segments without prompts because none has a pre-event baseline (item 7); the move from the method's own verifier to the fixed scorer, which reads only gold labels and the raw signal (item 8); the LSTM detector and the sampling protocol of 8 samples at temperature 0.7 and three seeds, both logged before they were run (items 9 and 10); a scorer fix for malformed claim timestamps (item 11); the LoRA protocol (item 12), whose first version diverged to NaN and was replaced by LoRA v2, with reporting fixes that change no claim score (items 13 and 14); a clustering bug that merged unhedged root-cause claims across events, fixed before any rescored number was examined (item 15); the replacement of a static-threshold LSTM detector by our reimplementation of the Telemanom detector, with its parameters tuned on development only (item 16); and the freeze of the test preregistration with the revised decision rule described above (item 17).

\paragraph{Post-hoc deviation 1: rebuilt test windows.}
The locked test windows and the original per-claim test outputs were lost when the cloud machines that held them were deleted.
The test windows were rebuilt with the frozen window configuration and labeled as a post-hoc, not locked, test set; they should equal the original windows but cannot be checked against them.
As a check, the four primary models were regenerated on the rebuilt windows under \tc{} and \tca{} for all three detectors, and the two base models under \ft{} with and without abstention, and compared with the original numbers by a rule fixed beforehand (a cell matches if the two 95\% intervals overlap or either mean lies inside the other interval).
All 28 primary cells matched, with no failure, and every regenerated value lies within the original 95\% interval.
Among the prompted models, the largest shifts are under \tm{}: 0.115 against 0.106 for the prompted 3B model and 0.107 against 0.100 for the prompted 7B model.
The evidence tables of all three detectors were rebuilt on the rebuilt windows with the frozen detector code; the \tm{} tables use a retrained LSTM forecaster bank, because the original bank was lost with the same machines, with the Telemanom threshold parameters unchanged.
The fine-tuned anchors use retrained LoRA v2 adapters, because the original adapters were lost with the same machines.

\paragraph{Post-hoc deviation 2: deterministic baseline and strict scorer.}
Both were added after the locked test.
The strict scorer specification was committed and hashed before any output was scored with it, and the baseline's weak-evidence threshold was fixed in advance.
Two bug fixes to the strict scorer after its freeze are logged in Appendix~\ref{app:strict}.

\paragraph{Post-hoc deviation 3: citation-isolation ablations.}
The ablation configurations, prompts, runners and scorer were frozen after the development run and before any test generation.
The protocol then regenerated the test anchors and required them to match the original test before the ablations were run; the anchor check passed (28 primary cells, 0 failures), and the test ablations \tnc{} and \floc{} were then run once, with all 12 model and seed runs completed without error.
The test ablations use the post-hoc rebuilt test windows and are themselves post-hoc deviations; they are compared only with the anchors regenerated in the same run, never with the original test numbers.
The ablation runs, including the smoke test, the development run, the regenerated anchors and the test ablations, used 11.31 H200-hours in total.

\paragraph{Post-hoc deviation 4: filtered scripts and matched-yield control.}
The filtered scripts filter the table as the fine-tuning targets do. They were defined and tuned on development only and scored once on the rebuilt test windows, on CPU and without rerunning any model (Appendix~\ref{app:filtered}); no variant was designated as primary before test scoring, and all three are reported. The matched-yield control of Section~\ref{sec:filtered}, with its $|$peak $z|$ ranking of script rows and development-tuned scripts that keep one to three rows, was added after the test scoring of the filtered scripts, again on CPU and without rerunning any model. The development-trained script rankers, the learned rankers for the model, the retraining shift, the stratified bootstraps and the lag check of Appendix~\ref{app:ranker} were added after the matched-yield control, also on CPU.

\paragraph{Multiplicity.}
For the 24 model-versus-baseline comparisons per scorer on the test split, two-sided bootstrap $p$-values from the resamples behind Tables~\ref{tab:primary} and~\ref{tab:tc} (a $p$ of 0 replaced by $1/2000$) with Holm's correction leave all 21 fixed-scorer and 20 strict-scorer comparisons whose intervals exclude zero significant at 0.05, at adjusted values of at most 0.036. The comparisons on development and with the filtered scripts are not corrected.
The ablation aggregate stores two-sided bootstrap $p$-values for its 96 paired comparisons, to which we applied Holm, over all 96 and within each contrast of 24; a stored $p$-value of 0 (no bootstrap replicate of the opposite sign) was replaced by the resampling floor $1/2000$.
Over all 96, three of the 24 citation-instruction comparisons survive, at adjusted values of 0.048 to 0.050 (we count an adjusted value at or below 0.05 as significant), as do 70 of the other 72; within their own contrasts, three citation-instruction comparisons survive ($-$0.016 and $-$0.026 for the prompted 3B model under \tm{}, 0.012 for the fine-tuned 3B model under \orc{}), all 24 localization-versus-free-text and all 24 anchor comparisons, and 23 of the 24 comparisons of localization with the cited table.

\paragraph{LLM judge and human adjudication.}
In the original study a local Qwen3-32B judge \citep{yang2025qwen3} agreed with the fixed scorer at about chance level on 200 test claims (Cohen's $\kappa$ 0.056).
The per-claim judge outputs were lost with the cloud machines, and no judge was rerun on the regenerated outputs, so we could not build a human adjudication sample of judge and scorer disagreements.
We draw no conclusion from the judge.

\end{document}